%% file: main_opd.tex
\pdfoutput=1
\PassOptionsToPackage{table}{xcolor}
\documentclass[11pt,letterpaper,onecolumn]{googledeepmind}
\input{styles/palette}
\usepackage[authoryear,sort&compress,round]{natbib}
\input{styles/title_card.tex}
\input{styles/theorems}

\usepackage{graphicx}
\usepackage{wrapfig}
\input{styles/figure-layout}
\usepackage{flafter}
\usepackage{placeins}
\renewcommand{\topfraction}{0.9}
\renewcommand{\bottomfraction}{0.65}
\renewcommand{\textfraction}{0.1}
\renewcommand{\floatpagefraction}{0.75}
\usepackage{booktabs}
\usepackage{xurl}
\usepackage{titletoc}
\usepackage{tabularx}
\usepackage{array}
\usepackage{xcolor}
\usepackage{makecell}
\usepackage{adjustbox}
\usepackage{multirow}
\usepackage{fancyhdr}
\usepackage{enumitem}

\usepackage{algorithm}
\usepackage{listings}

\lstdefinestyle{probepython}{
    language=Python,
    basicstyle=\footnotesize\ttfamily\color{OPDReferenceInk!85!black},
    keywordstyle=\bfseries\color{OPDPurpleInk},
    commentstyle=\itshape\color{OPDReferenceInk!75},
    stringstyle=\color{OPDCoralInk},
    numberblanklines=true,
    emph={rollout,token_advantages,select_positions,update_student},
    emphstyle=\color{OPDBlueInk},
    numbers=left,
    numberstyle=\scriptsize\color{OPDReferenceInk!55},
    numbersep=8pt,
    xleftmargin=1.8em,
    frame=none,
    backgroundcolor=\color{white},
    showstringspaces=false,
    keepspaces=true,
    columns=fullflexible,
    breaklines=true,
    aboveskip=3pt,
    belowskip=2pt,
    tabsize=4
}

\setlist[itemize,enumerate]{
    topsep=0.4\baselineskip,
    itemsep=0.4\baselineskip,
    parsep=0pt,
    partopsep=0pt
}
\input{styles/takeaways}

\renewcommand{\footerfont}{\color{black}\normalfont\fontsize{9.5}{11.5}\selectfont}


\newcolumntype{Y}{>{\raggedright\arraybackslash}X}

\usepackage{soul}

\definecolor{OPDLinkUnderline}{HTML}{93B4FE}
\newif\ifOPDLinkUnderline
\OPDLinkUnderlinetrue
\DeclareRobustCommand{\namedref}[3][]{\leavevmode\begingroup
  \ifOPDLinkUnderline
    \hypersetup{pdfborder={0 0 1},pdfborderstyle={/S/U/W 0.4},linkbordercolor=OPDLinkUnderline}\else
    \hypersetup{pdfborder={0 0 0}}\fi
  \hyperref[#3]{\mbox{#2}~\ref*{#3}#1}\endgroup
}
\DeclareRobustCommand{\equationrange}[2]{\leavevmode\begingroup
  \ifOPDLinkUnderline
    \hypersetup{pdfborder={0 0 1},pdfborderstyle={/S/U/W 0.4},linkbordercolor=OPDLinkUnderline}\else
    \hypersetup{pdfborder={0 0 0}}\fi
  \hyperref[#1]{\mbox{Equations}~\ref*{#1}--\ref*{#2}}\endgroup
}
\newcommand{\secref}[1]{\namedref{Section}{#1}}
\newcommand{\figref}[2][]{\namedref[#1]{Figure}{#2}}
\newcommand{\tabref}[2][]{\namedref[#1]{Table}{#2}}
\newcommand{\equationref}[1]{\namedref{Equation}{#1}}
\newcommand{\algref}[1]{\namedref{Algorithm}{#1}}
\newcommand{\appref}[1]{\namedref{Appendix}{#1}}

\definecolor{ourgray}{RGB}{242,242,242}

\newcommand{\opddisplayspacing}{\setlength{\abovedisplayshortskip}{\abovedisplayskip}\setlength{\belowdisplayshortskip}{\belowdisplayskip}}
\AddToHook{env/equation/begin}{\opddisplayspacing}
\AddToHook{env/align/begin}{\opddisplayspacing}

\reportinstitutions{\raisebox{-0.5\height}{\includegraphics[height=11.2mm]{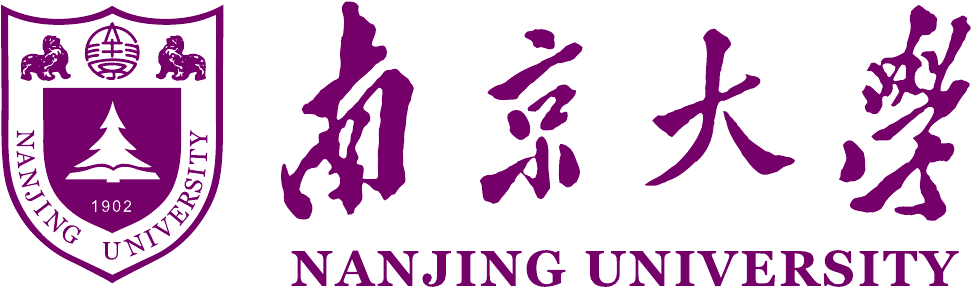}}\hspace{7.0mm}\raisebox{\dimexpr-0.5\height-0.10mm\relax}[5.6mm][5.6mm]{\includegraphics[height=11.5mm]{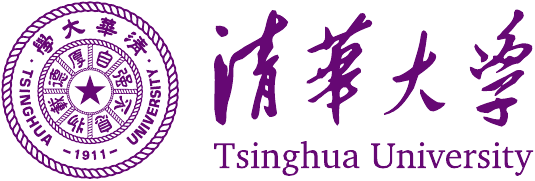}}}

\makeatletter
\titleformat{\paragraph}[runin]
{\normalfont\normalsize\bfseries}
{}{0pt}
{#1\@addpunct{.}}
\makeatother
\titlespacing*{\paragraph}{0pt}{0pt}{1em}

\reportauthornote{\raisebox{0.45ex}{\scriptsize\ReportEqualContributionMark}\ Equal Contribution.\quad
\ReportCorrespondingAuthorMark\ Corresponding Author (\href{mailto:wuz@nju.edu.cn}{\texttt{wuz@nju.edu.cn}}).}
\reportdate{December~2026}
\reportproject{https://njunlp.github.io/Signs-OPD/}
\reportgithub{https://github.com/NJUNLP/Signs-OPD}

\title{
A Few Advantage Signs Can Make or Break On-Policy Distillation
}

\tcbset{opdabstractbox/.append style={before skip=4.5mm}}
\author[{\ReportEqualContributionMark},1{,}2]{Yanquan Chen}
\author[{\ReportEqualContributionMark},1{,}2]{Kangzhi Zhang}
\author[3,\ReportEqualContributionMark]{Bingxiang He}
\author[1{,}2]{Yufei Chen}
\author[1{,}2]{Mingyu Pei}
\author[1{,}2]{Zhangtai Wu}
\author[1{,}2]{Ran He}
\author[1{,}2]{Jinrui Jiang}
\author[1{,}2]{Xuanwang Zhang}
\author[1{,}2]{Weihao Chen}
\author[{\ReportCorrespondingAuthorMark},1{,}2]{Zhen Wu}
\author[1{,}2]{Xinyu Dai}
\affil[1]{National Key Laboratory for Novel Software Technology, Nanjing University, China}
\makeatletter
\renewcommand\AB@affilsep{\protect\\[2pt]\protect\Affilfont}
\makeatother
\affil[2]{School of Artificial Intelligence, Nanjing University, China}
\affil[3]{Tsinghua University}
\correspondingauthor{wuz@nju.edu.cn}

\input{sections/abstract}
\begin{document}
\maketitle

\input{sections/teaser}
\input{sections/01_introduction}
\input{sections/02_advantage_signs}

\input{sections/03_sign_probing}

\input{sections/04_critical_positions}

\input{sections/05_mechanisms}
\input{sections/06_practical_mitigation}
\input{sections/07_related_work}
\input{sections/08_conclusion}

\clearpage

\bibliography{references}

\clearpage
\appendix
\renewcommand{\topfraction}{0.90}
\renewcommand{\bottomfraction}{0.75}
\renewcommand{\textfraction}{0.10}
\renewcommand{\floatpagefraction}{0.80}
\setcounter{topnumber}{3}
\setcounter{bottomnumber}{2}
\setcounter{totalnumber}{4}

\phantomsection
\section*{Appendix}
\addcontentsline{toc}{section}{Appendix}
\startcontents[appendices]
\begingroup
\linespread{0.94}\selectfont
\printcontents[appendices]{}{1}{}
\endgroup

\clearpage
\AddToHook{cmd/section/before}{\FloatBarrier}

\input{sections/appendix/A_experimental_details}
\input{sections/appendix/B_advantage_sign_details}
\input{sections/appendix/C_probing_results}
\input{sections/appendix/D_mechanisms_details}
\input{sections/appendix/E_early_rl_checkpoints}
\input{sections/appendix/E_extended_related_work}
\clearpage
\endgroup
\end{document}

%% file: styles/palette.tex
\definecolor{OPDGold}{HTML}{FABC00}
\definecolor{OPDGoldInk}{HTML}{9B6200}
\definecolor{OPDGoldPale}{HTML}{FFF0D9}
\definecolor{OPDBlue}{HTML}{56A2FF}
\definecolor{OPDBlueInk}{HTML}{155DFC}
\definecolor{OPDBluePale}{HTML}{DFECFF}
\definecolor{OPDPurple}{HTML}{A686FF}
\definecolor{OPDPurpleInk}{HTML}{6E2BC6}
\definecolor{OPDPurplePale}{HTML}{EEE5FF}
\definecolor{OPDCoral}{HTML}{FF6568}
\definecolor{OPDCoralInk}{HTML}{B42336}
\definecolor{OPDCoralPale}{HTML}{FEDFE1}
\definecolor{OPDNeutralPale}{HTML}{E5E7EB}
\definecolor{OPDReferenceInk}{HTML}{374151}

\hypersetup{linkcolor=OPDBlueInk,citecolor=OPDPurpleInk,urlcolor=OPDBlueInk}

%% file: styles/title_card.tex
\usepackage[skins]{tcolorbox}
\usepackage{etoolbox}
\usepackage{fontawesome5}

\definecolor{OPDCardBackground}{HTML}{F5F6F8}
\definecolor{OPDAccent}{HTML}{101828}
\definecolor{OPDMuted}{HTML}{667085}
\definecolor{GitHubMark}{HTML}{000000}
\definecolor{MetadataInk}{HTML}{111111}
\definecolor{HuggingFaceGray}{HTML}{6B7280}

\tcbset{
  opdheaderbox/.style={
    enhanced,
    frame hidden,
    interior hidden,
    boxrule=0pt,
    boxsep=0pt,
    sharp corners,
    left=0pt,
    right=0pt,
    top=0pt,
    bottom=3.0mm,
    before skip=0pt,
    after skip=0pt,
    borderline south={0.8pt}{0pt}{black},
  },
  opdtitlebox/.style={
    enhanced,
    frame hidden,
    interior hidden,
    boxrule=0pt,
    sharp corners,
    left=0pt,
    right=0pt,
    top=0pt,
    bottom=0pt,
    before skip=6.4mm,
    after skip=0pt,
  },
  opdabstractbox/.style={
    enhanced,
    frame hidden,
    interior hidden,
    boxrule=0pt,
    sharp corners,
    left=0pt,
    right=0pt,
    top=4.3mm,
    bottom=0pt,
    before skip=8.4mm,
    after skip=5.0mm,
    borderline north={0.8pt}{0pt}{black},
  }
}

\newlength{\ReportMarkWidth}
\newcommand{\ReportMark}{\begin{minipage}[b]{35mm}
    \raggedright
    \setlength{\parskip}{0.5mm}{\color{OPDAccent}\sffamily\bfseries\fontsize{17}{18}\selectfont OPD}\par
    {\color{OPDMuted}\sffamily\fontsize{7}{8}\selectfont RESEARCH REPORT}
  \end{minipage}}
\newdateformat{opdreportdate}{\monthname[\THEMONTH]~\THEYEAR}
\newcommand{\ReportDate}{\opdreportdate\today}
\newcommand{\ReportFooterNote}{Preprint}
\newcommand{\ReportAuthorNote}{}
\DeclareRobustCommand{\ReportMetadataIcon}[1]{\makebox[1.15em][c]{#1}\hspace{0.18em}}
\newcommand{\ReportEqualContributionMark}{*}

\DeclareRobustCommand{\ReportCorrespondingAuthorMark}{\if\relax\the\correspondingauthor\relax
    \textcolor{MetadataInk}{\faEnvelope[regular]}\else
    \href{mailto:\the\correspondingauthor}{\textcolor{MetadataInk}{\faEnvelope[regular]}}\fi}
\newcommand{\ReportProjectURL}{}
\newcommand{\ReportProjectLabel}{Project Page}
\newcommand{\ReportGitHubURL}{}
\newcommand{\ReportGitHubLabel}{Code}
\newcommand{\ReportHuggingFaceURL}{}
\newcommand{\ReportHuggingFaceLabel}{Models \& Data}
\newcommand{\ReportHuggingFaceIcon}{figures/logos/hf-logo.png}
\newif\ifReportResources
\newlength{\ReportMetadataTopSep}
\newcommand{\reportinstitutions}[1]{\setlength{\ReportMarkWidth}{0.74\textwidth}\renewcommand{\ReportMark}{#1}}
\newcommand{\reportdate}[1]{\renewcommand{\ReportDate}{#1}}

\newcommand{\reportauthornote}[1]{\renewcommand{\ReportAuthorNote}{#1}}
\newcommand{\reportproject}[2][Project Page]{\ReportResourcestrue
  \renewcommand{\ReportProjectLabel}{#1}\renewcommand{\ReportProjectURL}{#2}}
\newcommand{\reportgithub}[2][Code]{\ReportResourcestrue
  \renewcommand{\ReportGitHubLabel}{#1}\renewcommand{\ReportGitHubURL}{#2}}

\renewcommand{\absfont}{\normalfont\linespread{1.2}\fontsize{10}{12}\selectfont}

\renewcommand{\titlefont}{\color{black}\normalfont\bfseries\fontsize{15.3}{21}\selectfont}

\renewcommand\Affilfont{\normalfont\fontsize{9}{11}\selectfont}
\ExplSyntaxOn
\NewDocumentCommand{\ReportResourceURL}{m}{
  \group_begin:
  \tl_set:Nx \l_tmpa_tl {#1}
  \regex_replace_once:nnN {\A https?://} {} \l_tmpa_tl
  \regex_replace_once:nnN {/\Z} {} \l_tmpa_tl
  \href{#1}{\exp_args:NV \nolinkurl \l_tmpa_tl}
  \group_end:
}
\NewDocumentCommand{\ReportGitHubDisplayURL}{m}{
  \group_begin:
  \tl_set:Nx \l_tmpa_tl {#1}
  \regex_replace_once:nnN {\A https?://(?:www\.)?github\.com/} {} \l_tmpa_tl
  \regex_replace_once:nnN {/\Z} {} \l_tmpa_tl
  \href{#1}{\exp_args:NV \nolinkurl \l_tmpa_tl}
  \group_end:
}
\NewDocumentCommand{\ReportShortURL}{m}{
  \group_begin:
  \tl_set:Nx \l_tmpa_tl {#1}
  \regex_replace_once:nnN {/\Z} {} \l_tmpa_tl
  \regex_replace_once:nnN {\A.*/} {} \l_tmpa_tl
  \href{#1}{\exp_args:NV \nolinkurl \l_tmpa_tl}
  \group_end:
}
\NewDocumentCommand{\ReportAuthorMarks}{m}{
  \group_begin:
  \seq_clear:N \l_tmpa_seq
  \seq_clear:N \l_tmpb_seq
  \clist_map_inline:nn {#1}{
    \regex_match:nnTF {\A[0-9]+\Z} {##1}
      {\seq_put_right:Nn \l_tmpb_seq {##1}}
      {\seq_put_right:Nn \l_tmpa_seq {##1}}
  }
  \seq_concat:NNN \l_tmpa_seq \l_tmpa_seq \l_tmpb_seq
  \seq_use:Nn \l_tmpa_seq {\,}
  \group_end:
}
\ExplSyntaxOff

\makeatletter
\renewcommand\AB@authnote[1]{\raisebox{0.45ex}{\normalfont\scriptsize\ReportAuthorMarks{#1}}}
\renewcommand\AB@affilsepx{\protect\quad\protect\Affilfont}
\newif\ifopd@hasmetadata
\newif\ifopd@hasfirstresourcerow
\newcommand{\opd@resourceurl}[1]{\ReportResourceURL{#1}}
\newcommand{\opd@metaicon}[1]{\ReportMetadataIcon{#1}}
\newcommand{\opd@renderresources}{\begingroup
  \normalfont\fontsize{9}{12}\selectfont
  \setlength{\parskip}{0pt}\centering
  \opd@hasfirstresourcerowfalse
  \sbox\z@{\ifdefempty{\ReportProjectURL}{}{\opd@hasfirstresourcerowtrue
      \mbox{\opd@metaicon{\textcolor{MetadataInk}{\faGlobe}}\textbf{\ReportProjectLabel:}\ 
        \ReportShortURL{\ReportProjectURL}}}\ifdefempty{\ReportGitHubURL}{}{\ifopd@hasfirstresourcerow
        \hspace{1.6em}\fi
      \opd@hasfirstresourcerowtrue
      \mbox{\opd@metaicon{\textcolor{GitHubMark}{\faGithub}}\textbf{\ReportGitHubLabel:}\ 
        \ReportShortURL{\ReportGitHubURL}}}}\ifdim\wd\z@>\linewidth
    \resizebox{\linewidth}{!}{\usebox\z@}\else
    \usebox\z@\fi
  \ifdefempty{\ReportHuggingFaceURL}{}{\ifopd@hasfirstresourcerow
      \par\smallskip
    \fi
    \mbox{\opd@metaicon{\raisebox{-0.18em}{\includegraphics[height=1.15em]{\ReportHuggingFaceIcon}}}\textbf{\ReportHuggingFaceLabel:}\ 
      \opd@resourceurl{\ReportHuggingFaceURL}}}\par
  \endgroup
}

\fancypagestyle{opdtitle}{\fancyhf{}\fancyfoot[L]{{\footerfont\itshape\ReportFooterNote}}\fancyfoot[R]{{\footerfont\thepage}}}

\renewcommand{\abscontent}{\noindent
  \parbox{\linewidth}{\textbf{Abstract $\vert$}\ \absfont\theabstract}\@ifundefined{@keywords}{}{\vskip1em\noindent{\keywordsfont Keywords: \@keywords}}}

\renewcommand{\maketitle}{\thispagestyle{opdtitle}
  \vspace*{-18.0mm}\begin{tcolorbox}[opdheaderbox]
    \begin{minipage}[c]{\ReportMarkWidth}
      \ReportMark
    \end{minipage}\hfill
    \begin{minipage}[c]{\dimexpr\linewidth-\ReportMarkWidth-2mm\relax}
      \raggedleft
      {\normalfont\itshape\fontsize{10}{12}\selectfont \ReportDate}
    \end{minipage}
  \end{tcolorbox}
  \opd@hasmetadatafalse
  \ifx\ReportAuthorNote\@empty\else
    \opd@hasmetadatatrue
  \fi

  \begin{tcolorbox}[opdtitlebox]
    \bgroup
    \setlength{\parindent}{0pt}\begin{list}{}{\setlength{\leftmargin}{0pt}\setlength{\rightmargin}{0pt}\setlength{\labelwidth}{0pt}\setlength{\labelsep}{0pt}\setlength{\itemindent}{0pt}\setlength{\listparindent}{0pt}\setlength{\itemsep}{4.6mm}\setlength{\parsep}{0pt}\setlength{\topsep}{0pt}\setlength{\partopsep}{0pt}}
      \item {\centering\titlefont
        \vphantom{\fontsize{17.5}{21}\selectfont\@title}\smash{\ignorespaces\@title\unskip}\par}\item {\centering\@author\par}\end{list}\ifopd@hasmetadata
      {\normalfont\fontsize{8.5}{11}\selectfont
       \begin{list}{}{\setlength{\leftmargin}{0pt}\setlength{\rightmargin}{0pt}\setlength{\labelwidth}{0pt}\setlength{\labelsep}{0pt}\setlength{\itemindent}{0pt}\setlength{\listparindent}{0pt}\setlength{\itemsep}{0pt}\setlength{\parsep}{0pt}\setlength{\topsep}{\ReportMetadataTopSep}\setlength{\partopsep}{0pt}}
         \ifx\ReportAuthorNote\@empty\else
           \item {\centering\ReportAuthorNote\par}\fi
       \end{list}}\fi
    \ifReportResources
      \vskip 0.3mm
      \opd@renderresources
    \fi
    \egroup
  \end{tcolorbox}
  \begin{tcolorbox}[opdabstractbox]
    \setlength{\parskip}{0pt}\abscontent\par
  \end{tcolorbox}}
\makeatother

%% file: styles/theorems.tex
\theoremstyle{plain}

\theoremstyle{definition}

%% file: styles/takeaways.tex
\usepackage[skins]{tcolorbox}
\usepackage{enumitem}

\colorlet{OPDTakeawayBackground}{OPDBluePale}

\tcbset{
  opdtakeaways/.style={
    enhanced,
    unbreakable,
    colback=OPDTakeawayBackground,
    colframe=black,
    coltext=black,
    boxrule=0.65pt,
    arc=3mm,
    outer arc=3mm,
    left=3mm,
    right=3mm,
    top=4mm,
    bottom=2.5mm,
    before skip=12pt plus 2pt,
    after skip=10pt plus 2pt,
    fontupper=\normalfont\normalsize,
    fonttitle=\normalfont\normalsize\bfseries,
    coltitle=white,
    colbacktitle=black,
    attach boxed title to top left={xshift=4mm,yshift=-2mm},
    boxed title style={
      boxrule=0pt,
      arc=1mm,
      outer arc=1mm,
      left=2.5mm,
      right=2.5mm,
      top=1mm,
      bottom=1mm,
    },
    before upper={\setlength{\parindent}{0pt}\setlength{\parskip}{4pt}\setlist[itemize]{leftmargin=1.4em,labelsep=0.5em,
        topsep=0pt,partopsep=0pt,parsep=0pt,itemsep=4pt}},
  },
}

\newtcolorbox{takeaways}[1][Takeaways]{opdtakeaways,title={#1}}

%% file: sections/abstract.tex
\begin{abstract}
On-policy distillation (OPD) trains a student using dense teacher supervision via token-level advantages. 
We find that stronger teachers can yield worse OPD outcomes than weaker ones across domains and model families.
We trace this failure in OPD to a few opposite advantage signs between the teachers.
Specifically, we compare the OPD dynamics between effective and ineffective teachers and decompose their advantages into sign and magnitude during training. 
We find that swapping only signs between the two teachers swaps their OPD outcomes.
Yet in most domains, the student still improves when we flip nearly half of the effective teacher's signs at random.
By contrast, further analysis shows that the student can retain nearly all of the OPD gain when we keep only the signs at the 20\% of positions with the largest advantage magnitudes from effective teachers and flip the rest.
At these critical positions, the two teachers often assign opposite advantage signs to the same token.
Replacing the ineffective teacher's signs with those of the effective teacher only at critical positions where they disagree closes nearly 90\% of the OPD performance gap.
Even simply masking these updates with opposite signs can turn a drop in student performance into a substantial gain with the same teacher.
However, identifying which updates to mask remains difficult without a reference.
We find that the student's own early reinforcement learning (RL) checkpoint provides a useful reference, and starting OPD from it yields further gains when we mask updates that oppose earlier RL at critical positions.
Thus, what a student learns through early RL can also guide how it learns from a stronger teacher in OPD.
\end{abstract}

%% file: sections/teaser.tex
\noindent\begin{minipage}[t]{\linewidth}
    \captionsetup{type=figure,skip=6pt}
    \centering
    \includegraphics[width=\linewidth,pagebox=cropbox]
        {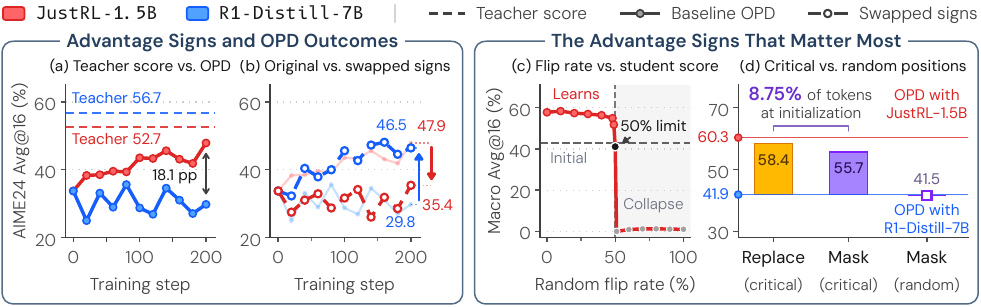}
    \caption{
    Why can a stronger teacher yield a worse student?
    (a) DeepSeek-R1-Distill-Qwen-7B (R1-Distill-7B) scores higher than JustRL-DeepSeek-1.5B (JustRL-1.5B) on AIME24, yet degrades OPD performance while JustRL-1.5B improves it.
    (b) Swapping the two teachers' advantage signs while keeping their magnitudes fixed swaps their OPD outcomes.
    (c) Yet the student still improves when we randomly flip nearly half of JustRL-1.5B's signs.
    (d) 
    The two teachers often disagree on the sign at positions that matter most for OPD. 
    Replacing R1-Distill-7B's signs at these positions with JustRL-1.5B's nearly closes the gap between their OPD outcomes. 
    Moreover, masking these updates with opposite signs (8.75\% of tokens at initialization) restores OPD performance.
    }
    \label{fig:1}
\end{minipage}

%% file: sections/01_introduction.tex
\section{Introduction}
\label{intro}

In on-policy distillation (OPD), the student model generates its own rollouts, and the teacher model evaluates each token~\citep{Gu2024MiniLLM,Agarwal2024GKD}, providing dense supervision through token-level advantages.
It is natural to choose a stronger teacher, which performs better on the target task.
However, stronger teachers can yield worse OPD outcomes than weaker ones, and can even become ineffective OPD teachers that degrade student performance (\figref[a]{fig:1}), as prior work~\citep{li2026rethinking} observed in math.
Across four domains and two model families (Qwen and OLMo), we find that stronger teachers can underperform weaker ones in OPD, even when both are effective (\figref{fig:teacher-reversal2}, \appref{app:detailed-results}).

This observation raises our central research question: \emph{what mechanism causes the same student to learn less from a stronger teacher in OPD?}
Answering this question matters in practice.
Distillation is meant to transfer capabilities from an existing strong model quickly and cheaply~\citep{yang2025qwen3technicalreport}.
Switching to a weaker teacher does not solve this problem, because we still need to find or train an effective teacher for each task, often through costly reinforcement learning (RL).

We find that much of the performance gap can be traced to a few opposite advantage signs between the two teachers.
For a given student, we compare an effective OPD teacher with an ineffective one. 
The two teachers may encourage the same token to different degrees, or one may encourage a token that the other discourages.
To distinguish these two possibilities, we vary advantage magnitudes and signs separately during training~(\secref{sec:teacher-reversal}).
When we set all nonzero magnitudes to the same constant, the performance gap remains.
By contrast, we find that swapping only the advantage signs between the two teachers swaps their OPD outcomes (\figref[b]{fig:1}).

{\setlength{\columnsep}{12pt}\setlength{\intextsep}{0pt}\begin{wrapfigure}[19]{r}{0.55\linewidth}
    \centering
    \includegraphics[width=\linewidth]{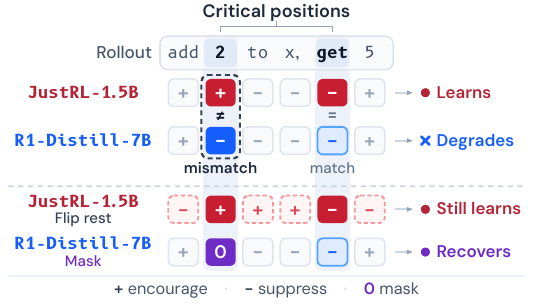}
    \captionsetup{skip=4pt}
    \caption{An illustrative example. 
    Switching from JustRL-1.5B~\citep{he2025justrl} to the stronger R1-Distill-7B degrades OPD outcomes. 
    With JustRL-1.5B, the student still improves even when we flip all signs outside the critical positions. 
    With R1-Distill-7B, masking out updates with opposite signs at these critical positions closes much of the gap.}
    \label{fig:intro-sign-intuition}
\end{wrapfigure}
Despite the importance of advantage signs, OPD remains robust to random sign flips (\figref[c]{fig:1}). 
The student still improves in most domains even when we flip nearly half of the effective teacher's advantage signs at random (\figref{fig:sign-robustness}). 

Given this robustness, why does switching to an ineffective teacher's signs cause a large performance drop?
To investigate this, we keep the number of sign flips fixed and vary which positions we flip (\secref{sec:sign-probing}).
We either select positions at random or choose those where the effective teacher assigns the largest advantage magnitudes. 
Since the latter normally carry the most weight in OPD, we set all nonzero magnitudes to one in both cases.
We find that preserving a random 20\% of the signs causes training to collapse.
However, as illustrated in \figref{fig:intro-sign-intuition}, the student retains nearly all the OPD gain when we preserve the signs at the 20\% of positions with the largest advantage magnitudes and flip the rest (\figref{fig:position-importance}).

At these \emph{critical positions}, effective and ineffective teachers often assign opposite signs to the same token (\secref{sec:sparse-bottleneck}).
At initialization, these mismatches account for less than 9\% of all valid tokens.
Yet replacing only these mismatched signs with those from the effective teacher closes nearly 90\% of the performance gap (\figref[d]{fig:1}, \figref{fig:probing-protocol}).
Even when we simply mask these updates, the student improves substantially with the same teacher that previously lowered its score.
We observe similar benefits from masking across domains (\figref{fig:disputed-credit-removal}).
Moreover, masking makes the student's parameter updates closer to RL updates, and this similarity correlates with OPD performance across runs.
\par}

Despite these gains, we still rely on an effective teacher as a reference to select which updates to mask.
Can we achieve similar gains without this reference (\secref{discussion})?
We find this challenging.
Mismatches in advantage signs are difficult to detect from next-token prediction.
Even when both teachers predict the same next token, they may assign it opposite advantage signs.
These mismatches are also difficult to filter out, as they occur throughout the response and across token types.
Meanwhile, none of the simple heuristics we tested, such as temperature scaling, recovered from OPD failure.

In our math experiments, the reference teacher is the student itself after RL. 
This raises a natural question: how early in RL training can the student serve as a useful reference for masking (\secref{sec:practical-mitigation})?
We find that a checkpoint from the first 10\% of RL training already recovers nearly half the masking gain achieved with the final checkpoint.
A checkpoint taken about a third of the way through RL recovers nearly all of it.
Since earlier checkpoints outperform the original student, we also start OPD from an early checkpoint.
At positions where RL changed the sampled token's log probability the most, we mask OPD updates that push it in the opposite direction.
Without masking, the student's score drops. 
With masking, it rises above the checkpoint's initial score, even with the same teacher.

In short, our results reframe this OPD failure: much of the gap stems from sign mismatches at critical positions, and masking them brings OPD updates closer to RL and recovers performance.
Thus, RL and distillation can work together: brief RL can act as a filter, making stronger teachers usable.

%% file: sections/02_advantage_signs.tex
\section{Tracing Poor OPD Outcomes to Advantage Signs}
\label{sec:teacher-reversal}

\subsection{On-Policy Distillation (OPD) with Reverse KL}
\label{sec:preliminaries}
On-policy distillation (OPD) transfers a teacher policy $\pi_T$ to a student policy $\pi_\theta$ by aligning the two policies on the student's own rollouts~\citep{Gu2024MiniLLM,Agarwal2024GKD}.
Given a prompt $x$, the student samples a response $y \sim \pi_\theta(\cdot \mid x)$. At position $t$, both policies condition on the prefix $h_t = (x, y_{<t})$.
We minimize the reverse Kullback--Leibler (RKL) divergence over the vocabulary $\mathcal V$:
\begin{equation}
    \min_\theta
    \mathbb{E}_{x,\, y \sim \pi_\theta(\cdot \mid x)}
    \left[
        \sum_{t=1}^{|y|}
        D_{\mathrm{KL}}\!\left(
            \pi_\theta(\cdot \mid h_t)
            \,\Vert\,
            \pi_T(\cdot \mid h_t)
        \right)
    \right].
    \label{eq:opd-token-kl}
\end{equation}
Because rollouts are sampled from $\pi_\theta$, training stays on-policy while providing dense token-level supervision.
At each prefix $h_t$, taking the negative gradient of the token-level reverse KL yields a policy-gradient update:
\begin{equation}
    -\nabla_\theta D_{\mathrm{KL}}\!\left(
        \pi_\theta(\cdot \mid h_t)
        \,\Vert\,
        \pi_T(\cdot \mid h_t)
    \right)
    =
    \mathbb{E}_{y_t \sim \pi_\theta(\cdot \mid h_t)}
    \!\left[
        \log\frac{\pi_T(y_t \mid h_t)}{\pi_\theta(y_t \mid h_t)}
        \,\nabla_\theta \log \pi_\theta(y_t \mid h_t)
    \right].
    \label{eq:distillation-advantage}
\end{equation}
Each token's update is weighted by its advantage,
$A_t = \log \pi_T(y_t \mid h_t) - \log \pi_\theta(y_t \mid h_t)$.
A positive advantage encourages the sampled token, while a negative advantage discourages it.
We study three ways of estimating the expectation in \equationref{eq:distillation-advantage}.
Sampled-token OPD uses the token generated by the student. Full-vocabulary OPD sums over all tokens, while Top-\(K\) OPD restricts the sum to the student's top-\(K\) predictions and renormalizes their probabilities (\appref{app:protocol-map}).

\subsection{Stronger Teachers Can Yield Worse OPD Outcomes}
\label{sec:inversion-signs}

\begin{figure}[t]
\centering
\includegraphics[width=\linewidth]{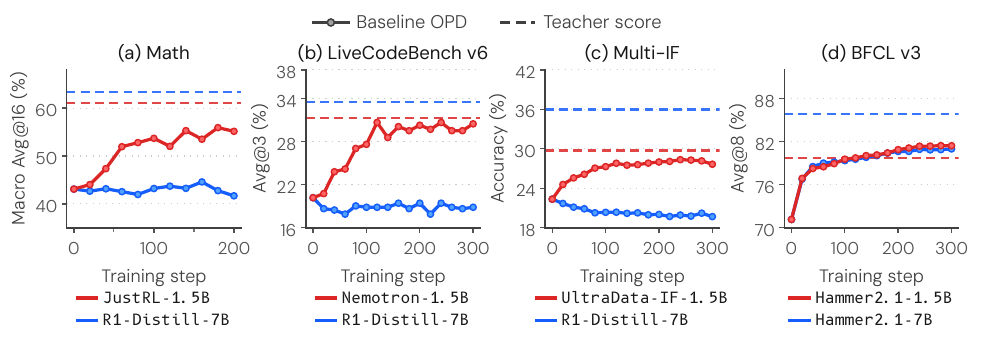}
\caption{
OPD training dynamics of paired stronger and weaker teachers across four domains.
In (a)~math, (b)~code, (c)~instruction following, and (d)~tool use, the weaker teacher achieves higher student performance after OPD.
}
\label{fig:teacher-reversal2}
\end{figure}

\paragraph{Experimental setup}
We compare pairs of teachers on the same student across four domains and six benchmarks.
We distinguish stronger and weaker teachers by their own benchmark scores.

We train DeepSeek-R1-Distill-Qwen-1.5B (R1-Distill-1.5B) on math (R1-Distill-7B vs.\ JustRL-1.5B), code generation (R1-Distill-7B vs.\ Nemotron-1.5B), and instruction following (R1-Distill-7B vs.\ UltraData-IF-1.5B), and we train Qwen2.5-Coder-1.5B-Instruct on tool use (Hammer2.1-7B vs.\ Hammer2.1-1.5B).
For math, we report Macro Avg@16 across AIME24, AIME25, and AMC23. 
Specifically, we sample 16 responses per problem, compute each benchmark's accuracy, and take their unweighted average.
\tabref{tab:experimental-setup} in \appref{app:implementation} lists full details about models, datasets, and benchmarks.

\paragraph{Validation}
\figref{fig:teacher-reversal2} shows that stronger teachers can yield worse OPD outcomes than weaker ones across all four domains.
On average, stronger teachers score 3.55 percentage points higher, yet improve their students by only 0.27 points, compared with 10.34 points for weaker teachers.
This phenomenon holds even on tool use, where both teachers improve the student.
\appref{app:detailed-results} provides further evidence across model families and between teachers of equal size.

\subsection{Advantage Signs Matter More Than Magnitudes}
\label{sec:dissecting-advantage}

\begin{figure}[t]
\centering
\includegraphics[width=\linewidth]{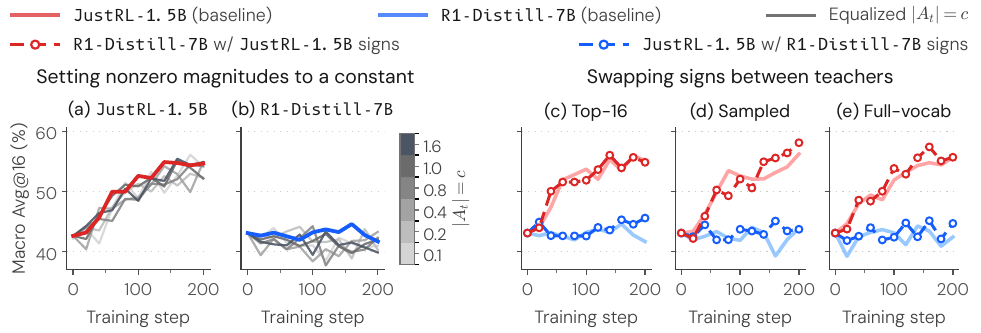}
\caption{
Setting all nonzero advantage magnitudes to the same constant has little effect on the performance gap.
Swapping signs swaps the teachers' OPD outcomes.
(a--b)~We keep each teacher's signs and set all nonzero magnitudes to the same constant \(c\in[0.1,1.6]\) under Top-16 OPD.
(c--e)~We keep each teacher's magnitudes and swap signs between JustRL-1.5B and R1-Distill-7B.
}
\label{fig:sign-magnitude}
\end{figure}

Why does the same student learn more from the weaker teacher?
For a fixed student and rollout, the advantages are the only terms in the OPD update that depend on the teacher (\equationref{eq:distillation-advantage}).
The two teachers may both increase (or both decrease) a token's probability by different amounts (different magnitudes), or one may increase it while the other decreases it (opposite signs).
To distinguish these two possibilities, we write each advantage as:
\begin{equation}
    A_t = s_t m_t,
    \qquad
    s_t = \operatorname{sign}(A_t) \in \{-1, 0, +1\},
    \quad
    m_t = |A_t|.
    \label{eq:advantage-decomp}
\end{equation}
We focus on the two math teachers, JustRL-1.5B and R1-Distill-7B.
If we set all nonzero advantage magnitudes to the same constant \(c\), does the gap between the two teachers disappear?

\paragraph{Set all nonzero magnitudes to a constant \(c\)}
\figref[a--b]{fig:sign-magnitude} shows that the gap persists.
We keep each teacher's original signs and run Top-16 OPD with six values of \(c\) ranging from 0.1 to 1.6.
Across all six values of \(c\), the student's Macro Avg@16 after 200 steps reaches 52--55\% with JustRL-1.5B but stays near its initial score with R1-Distill-7B (40--43\%).

If we swap only the signs between the two teachers while keeping their original magnitudes, do their OPD outcomes swap as well?

\paragraph{Swap signs between teachers}
\begin{samepage}
The answer is yes across all three OPD variants (\figref[c--e]{fig:sign-magnitude}).
Using JustRL-1.5B's signs with R1-Distill-7B's magnitudes raises the student's Macro Avg@16 from 42--44\% to 55--58\%.
For comparison, the student scores 55--56\% after OPD with JustRL-1.5B.
Conversely, using R1-Distill-7B's signs with JustRL-1.5B's magnitudes lowers the score to 44--46\%.
\appref{app:soul-swap-breakdown} reports results by math benchmark and extends the experiment to a larger student and other domains.

\end{samepage}
\paragraph{Summary}
Consistent with concurrent work~\citep{xiao2026tvregulated,lin2026klfree}, we also find that OPD remains effective with sign-only advantages.
Going further, we show that setting magnitudes to a constant keeps the gap between the two teachers, whereas swapping signs swaps their outcomes.

\subsection{OPD Tolerates Random Sign Flips}
\label{sec:sign-noise-cliff}

\begin{figure}[!h]
\centering
\includegraphics[width=0.94\linewidth]{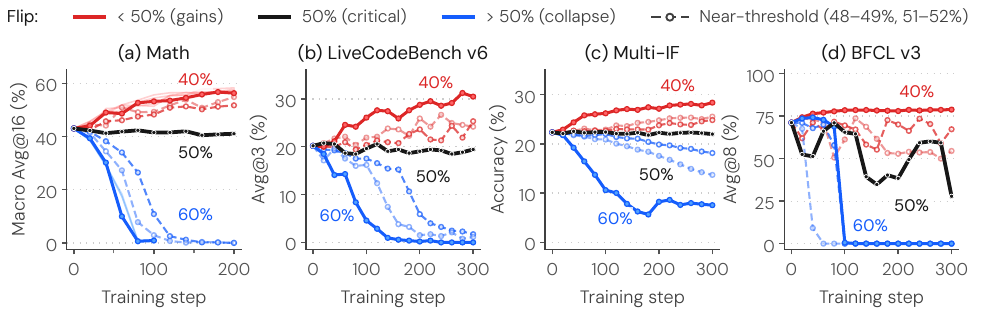}
\caption{
OPD training dynamics under random sign flips.
}
\label{fig:sign-robustness}
\end{figure}

Given the importance of advantage signs, one might expect OPD to be highly sensitive to sign errors.
To test this prediction, we use each pair's more effective teacher (\figref{fig:teacher-reversal2}).
Under sampled-token OPD, we randomly flip a fraction \(q\) of its nonzero advantage signs while keeping the original magnitudes.

\figref{fig:sign-robustness} shows that the student still improves in all four domains even when we flip 40\% of the advantage signs at random.
In most domains, gains persist even when we flip nearly half of the signs. 
Performance drops sharply once the flip rate exceeds 50\% (\appref{app:tool-sign-flips}).

%% file: sections/03_sign_probing.tex
\section{Which Advantage Signs Matter Most?}
\label{sec:sign-probing}

If the student can still improve in most domains with nearly half of the signs flipped at random, why does switching to an ineffective teacher's signs cause such a large drop in performance?
To test whether some signs matter more than others, we keep the number of sign flips fixed and vary which positions we flip.

\paragraph{Candidate positions}
The advantage magnitudes measure how much the teacher and student differ in the log probability they assign to a sampled token.
Positions with the largest magnitudes reflect the greatest teacher–student divergence, potentially making them more critical for OPD.
Thus, within each rollout batch, we rank all valid tokens by magnitude $|A_t^R|$ under an effective reference teacher $\pi_R$, select the top-$\rho$ fraction (default $20\%$) as the critical set $\mathcal{S}$, and uniformly sample a random subset of equal size as the baseline.

\paragraph{Positions vs. update weights}
In standard OPD with the reference teacher, the selected positions carry the largest weight in the gradient updates.
To isolate the effect of position, we use the original advantage magnitudes only to select positions and then set all nonzero magnitudes to one.
As shown in \secref{sec:dissecting-advantage}, this operation largely preserves OPD outcomes.
See \algref{alg:sign-probing} for the training loop.

{\setlength{\intextsep}{8pt plus 2pt minus 2pt}\begin{figure}[!h]
\centering
\includegraphics[width=\linewidth]{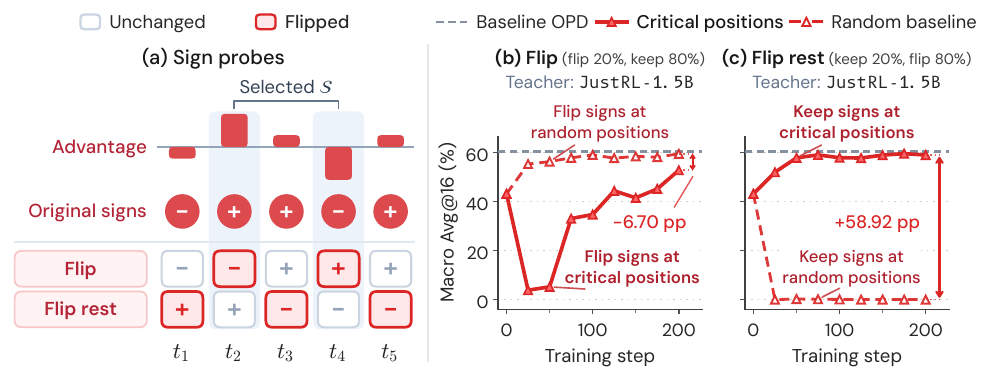}
\caption{
OPD is particularly sensitive to advantage signs at positions with large advantage magnitudes.
(a)~Illustration. 
On a five-token rollout, we select the two positions with the largest advantage magnitudes ($t_2$ and $t_4$) and flip signs either at these positions (Flip) or at all remaining positions (Flip rest).
(b--c)~Math OPD training dynamics of R1-Distill-1.5B under the Flip and Flip rest probes.
}
\label{fig:position-importance}
\end{figure}}

To test whether the selected positions are truly important, we report the results of our probing experiments via sign flipping ($+ \to -$, $- \to +$) in \figref{fig:position-importance}.

\paragraph{Sign flipping}
\figref[b]{fig:position-importance} shows that flipping signs at the selected positions yields a final score 6.7~pp lower than flipping the same number of signs at random, suggesting that OPD is sensitive to signs at these positions.
After 25 steps, the student scores just 3.8\% on math, compared with 55.3\% under random flipping.
Performance partially recovers later but remains below the random baseline (\appref{app:flip-recovery}).
Moreover, in \figref[c]{fig:position-importance}, we find that preserving the signs at these same positions is sufficient to retain nearly all of the OPD gain, even when we flip the remaining 80\% of signs, confirming that these positions are critical.
By contrast, when we instead preserve the same number of signs at random, performance collapses to 0\%.

\paragraph{Summary}
These results suggest that OPD is particularly sensitive to signs at positions where the reference teacher assigns the largest advantage magnitudes, consistent with concurrent findings by \citet{lin2026klfree}.
We call these positions \emph{critical positions}.

%% file: sections/04_critical_positions.tex
\Needspace{8\baselineskip}
\section{Can Sign Mismatches Explain Differences in OPD Performance?}
\label{sec:sparse-bottleneck}

\subsection{Sign Mismatches at Critical Positions}

\paragraph{Sign Mismatches}
At critical positions, effective and ineffective teachers often assign opposite advantage signs to the same sampled token.
We call these disagreements in advantage signs \emph{sign mismatches}.
JustRL-1.5B and R1-Distill-7B assign opposite advantage signs at 43.77\% of critical positions on math rollouts from the initial student (\appref{app:conflict-and-temp}).
Since critical positions comprise only 20\% of valid tokens, these sign mismatches account for just 8.75\% of all tokens.

\begin{figure}[!h]
\centering
\includegraphics[width=\linewidth]{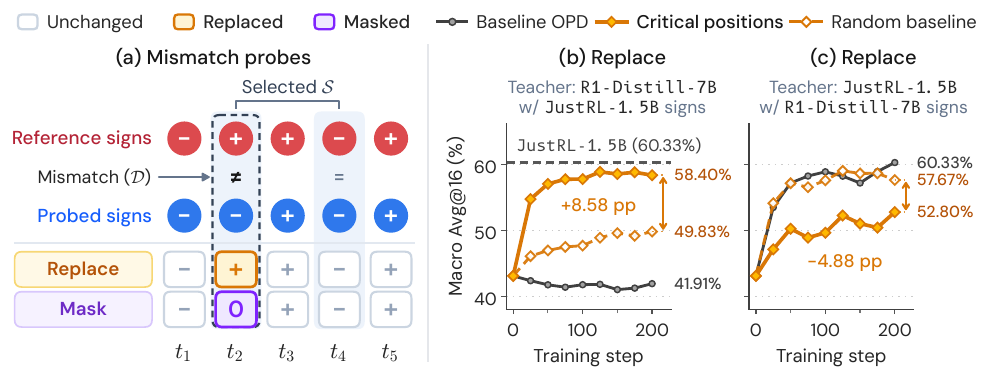}
\caption{
(a)~On the five-token rollout from \figref[a]{fig:position-importance}, $t_2$ and $t_4$ are the critical positions selected by the reference teacher's advantage magnitudes.
The probed teacher assigns the opposite sign at $t_2$ and the same sign at $t_4$. 
At $t_2$, we either replace the probed teacher's sign with the reference teacher's sign (Replace) or set the advantage to zero (Mask).
(b--c)~Math OPD training dynamics of R1-Distill-1.5B.
}
\label{fig:probing-protocol}
\end{figure}

\paragraph{Replacing mismatched signs}
\figref{fig:probing-protocol} shows that we can close nearly 90\% of the OPD performance gap between the two teachers simply by replacing one's signs with the other's at positions with sign mismatches (Replace, \figref[a]{fig:probing-protocol}).
In each batch, we randomly sample from all sign mismatches, matching the counts at critical positions separately for positive and negative advantages.
This random selection already closes 43.0\% of the gap (\figref[b]{fig:probing-protocol}), whereas
selecting critical positions more than doubles the gain to 89.5\%.
Conversely, replacing JustRL-1.5B's signs with R1-Distill-7B's lowers the score by 2.7 pp at random vs.\ 7.5 pp at critical positions (\figref[c]{fig:probing-protocol}).
Moreover, for both teachers, replacing mismatched signs outside the critical positions has a smaller effect (\appref{app:spatial-concentration}).

\begin{figure}[!h]
\centering
\includegraphics[width=\linewidth]{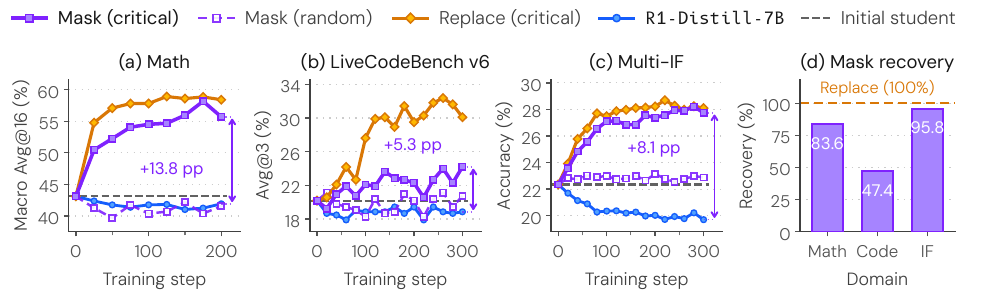}
\caption{
(a–c) OPD training dynamics.
(d) Gain recovered by Mask relative to Replace.
}
\label{fig:disputed-credit-removal}
\end{figure}

\paragraph{Masking mismatched signs}
\figref[a]{fig:disputed-credit-removal} shows that simply setting the advantages at these mismatched positions to zero (Mask, \figref[a]{fig:probing-protocol}) can recover a failed OPD run and yield substantial gains.
With R1-Distill-7B, masking these positions skips 13.9\% of token updates during OPD (\appref{app:spatial-concentration}) and raises the score from 41.9\% to 55.7\%, well above the initial student.
By contrast, random masking yields only 41.5\%.
Using JustRL-1.5B's signs at these positions further improves the score to 58.4\%.
\figref[b--c]{fig:disputed-credit-removal} further suggests the performance of masking is robust across domains.
We observe similar gains from masking on code generation and instruction following.
On tool use, where OPD already improves the student, masking also yields a smaller gain (\appref{app:tool-multiseed}).
Masking sign mismatches also outperforms random masking for OLMo-2 on Multi-IF (\appref{app:olmo-mask}).

\figref[d]{fig:disputed-credit-removal} shows that masking recovers about half of the gain from the Replace probe in code generation and most of it in math and instruction following.

\needspace{10\baselineskip}
{\setlength{\columnsep}{12pt}\setlength{\intextsep}{0pt}\begin{wraptable}[9]{r}{0.5\linewidth}
    \centering
    \captionsetup{skip=4pt}
    \caption{Masking within the critical set. Math Macro Avg@16 at step~200 (mean $\pm$ std over three training seeds).}
    \label{tab:within-set-masking}
    \footnotesize
    \setlength{\tabcolsep}{3pt}
    \renewcommand{\arraystretch}{1.12}
    \begin{tabular}{@{}lc@{}}
        \toprule
        \textbf{Masked positions} & \textbf{Macro Avg@16 (\%)} \\
        \midrule
        Mismatched signs & $\boldsymbol{50.84 \pm 0.76}$ \\
        Random & $40.67 \pm 0.32$ \\
        Matched signs & $32.33 \pm 0.65$ \\
        \bottomrule
    \end{tabular}
\end{wraptable}
\paragraph{Which positions are masked matters}
\tabref{tab:within-set-masking} shows that even within the critical set (tokens with the largest absolute advantages under the reference teacher), OPD performance depends strongly on which positions we mask.
In each batch, we compare three masked subsets within this set and
match the counts of masked positive and negative updates across them, leaving some mismatches unmasked.
With R1-Distill-7B, masking positions with matched signs lowers the average score by 8.34~pp relative to random masking, while masking those with mismatched signs raises it by 10.17~pp (\appref{app:spatial-concentration}).
\par}

\paragraph{Summary}
These results suggest that sign mismatches at critical positions account for much of the gap in OPD performance between effective and ineffective teachers.
The reference teacher guides training through the mask. Using its signs to decide which updates to skip can restore OPD gains.

\subsection{Robustness of the Probing Results}
\label{sec:ablations}

\begin{figure}[!h]
    \centering
    \includegraphics[width=\linewidth]{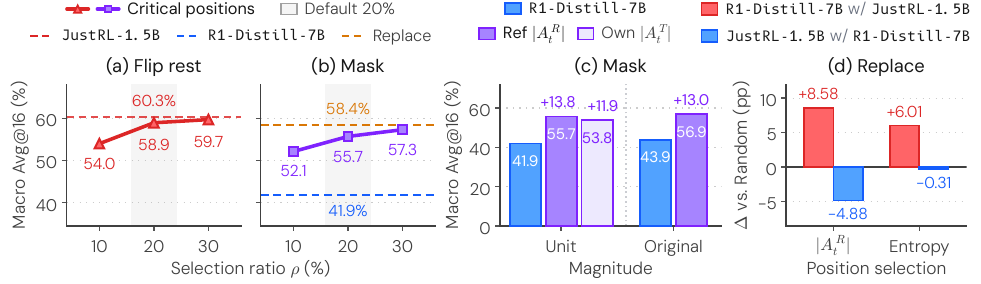}
    \caption{
        Ablations.
        (a--b)~Effect of the selection ratio $\rho$.
        (c)~Comparison of magnitude settings.
        (d)~Comparison of position selection methods.
    }
    \label{fig:probing-ablations}
\end{figure}

\paragraph{Selection ratio}
\figref[a--b]{fig:probing-ablations} shows that even when we select only 10\% of positions, the student improves under both the Flip rest and Mask probes.
Increasing the selection ratio from 20\% to 30\% brings only modest additional gains (\appref{app:selector-magnitude}).

\paragraph{Position selection and update weights}
In \figref[c]{fig:probing-ablations}, selecting positions by R1-Distill-7B's own advantage magnitudes also retains most of the gain from masking, only 1.9 points lower than using the reference teacher.
In this case, we need JustRL-1.5B only to identify sign mismatches.
With positions selected by JustRL-1.5B, masking yields similar gains with the original and unit advantage magnitudes (+13.0 vs. +13.8 pp).

\paragraph{Selecting positions by student entropy}
Can student entropy~\citep{xu2026tip} identify critical positions?
In \figref[d]{fig:probing-ablations}, we find that selecting positions by student entropy has a smaller effect than selecting by advantage magnitude when replacing signs between the two teachers.
The difference is more pronounced in the Flip rest probe.
Preserving only the signs at high-entropy positions yields 0.36\% Macro Avg@16, compared with 58.92\% when selecting by advantage magnitude (\appref{app:localization-controls}).
A closer look at the initial gradients shows that the selected tokens have a larger aggregate gradient norm than the remaining tokens only under magnitude selection, so Flip rest aligns positively with baseline OPD and negatively under entropy selection (\appref{app:flip-rest-gradients}).

\subsection{How Do Signs at Critical Positions Shape OPD Updates?}
\label{sec:why_critical}

{\setlength{\intextsep}{8pt}\begin{figure}[!h]
    \centering
    \includegraphics[width=\linewidth]{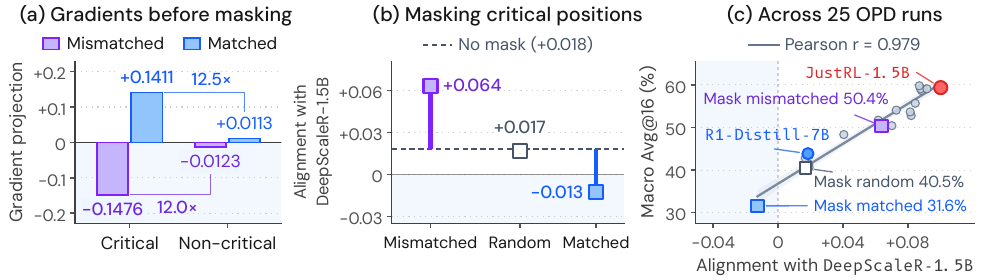}
    \captionsetup{skip=4pt}
    \caption{
        Signs at critical positions affect how closely OPD aligns with RL.
        (a)~Gradients from mismatched signs at critical positions oppose the RL update.
        (b)~Masking mismatched signs increases alignment after OPD.
        (c)~Across 25 non-collapsed math runs, alignment tracks scores ($r = 0.979$).
    }
    \label{fig:param-alignment}
\end{figure}}

\paragraph{Why can masking so few updates have such a large effect?}
\figref{fig:param-alignment}
shows that masking sign mismatches in OPD with R1-Distill-7B brings the student's update closer to the RL direction.
We identify mismatches using JustRL-1.5B and project the initial gradient onto the RL update from R1-Distill-1.5B to the independent RL model DeepScaleR-1.5B~\citep{deepscaler2025}.
In \figref[a]{fig:param-alignment}, we find that gradients from mismatched signs at critical positions oppose the RL update, while those from matched signs reinforce it.
Moreover, for both mismatched and matched signs, the absolute gradient projection onto the RL direction is about 12 times as large at critical positions as at non-critical positions.
In \figref[b]{fig:param-alignment}, we observe a similar result in the student's cumulative parameter updates after 200 OPD steps.
Masking mismatched signs at critical positions raises the cosine similarity between the OPD and RL parameter updates from +0.018 to +0.064.
By contrast, random masking has little effect (+0.017), and masking matched signs lowers it to \(-0.013\).

\paragraph{Alignment with RL tracks OPD performance}
\figref[c]{fig:param-alignment} shows that students whose updates align more closely with RL tend to achieve higher scores after OPD.
We examine 25 non-collapsed math OPD runs across different teachers and sign probes. 
The Pearson correlation between alignment with the RL model and OPD performance (Macro Avg@16) is 0.979. We observe similar correlations with two other RL models (\appref{app:param-alignment}).

\begin{figure}[!t]
    \centering
    \begin{minipage}[t]{0.485\linewidth}
        \centering
        \includegraphics[width=\linewidth]{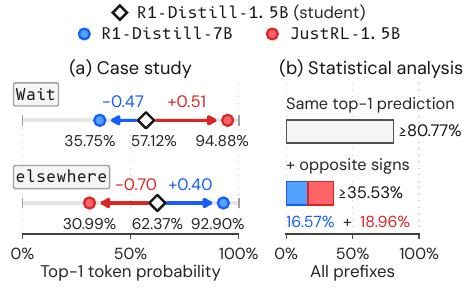}
        \captionsetup{skip=4pt}
        \caption{Teachers can agree on the most likely next token yet assign it opposite advantage signs.
        }
        \label{fig:teacher-top1-sign-disagreement}
    \end{minipage}\hfill\begin{minipage}[t]{0.485\linewidth}
        \centering
        \includegraphics[width=\linewidth]{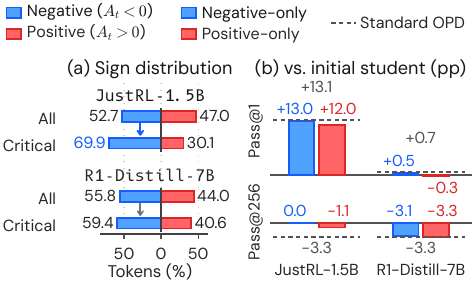}
        \captionsetup{skip=4pt}
        \caption{Keeping only one sign does not restore OPD gains with R1-Distill-7B.}
        \label{fig:justrl-positive-negative-passk}
    \end{minipage}
\end{figure}

%% file: sections/05_mechanisms.tex
\section{Can We Address Sign Mismatches Without a Reference Teacher?}
\label{discussion}

We can already select critical positions without a reference teacher, as shown in \figref[c]{fig:probing-ablations}.
However, we still need a reference teacher to decide which ones to mask.
Can we do so without a reference?

\subsection{Prediction Overlap Can Hide Sign Mismatches}
\label{sec:sign_disagreement}

\paragraph{Same prediction, opposite advantage signs}
In \figref{fig:teacher-top1-sign-disagreement}, both teachers predict “Wait” as the most likely next token. R1-Distill-7B assigns it a probability of 36\%, below the student's 57\%, while JustRL-1.5B assigns it 95\%. 
The two teachers therefore assign opposite advantage signs.
This occurs for at least 35.53\% of the 106.9M math prefixes we examine (\appref{app:teacher-sign-cases}).
We observe a similar phenomenon across domains.

\paragraph{Top-\(K\) overlap}
One simple heuristic would be to mask updates whenever the token sampled by the student falls outside R1-Distill-7B's top-16 predictions. 
However, 95.6\% of student tokens appear in both teachers' top-16 predictions. Among these tokens, the two teachers still assign opposite advantage signs 45.9\% of the time.

\begin{figure}[!t]
    \centering
    \begin{minipage}[t]{0.385\linewidth}
        \centering
        \includegraphics[width=\linewidth]{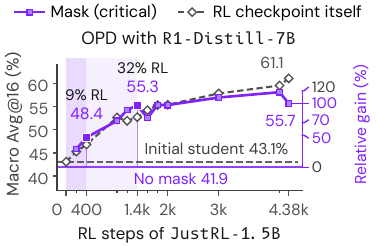}
        \captionsetup{skip=4pt}
        \caption{OPD performance curve when using early RL checkpoints.}
        \label{fig:cheap-rl-reference}
    \end{minipage}\hfill\begin{minipage}[t]{0.589\linewidth}
        \centering
        \includegraphics[width=\linewidth]{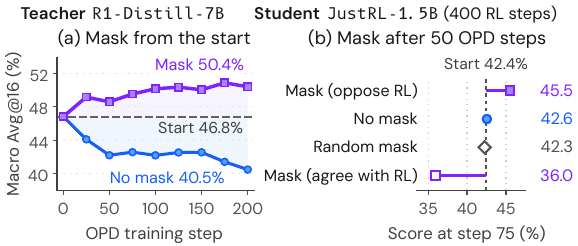}
        \captionsetup{skip=4pt}
        \caption{
        OPD starting from the 400-step RL checkpoint, with masking applied (a) from the start or (b) after 50 steps.}
        \label{fig:rl-shift-continued-opd}
    \end{minipage}
\end{figure}

\subsection{Simple Filtering and Temperature Scaling}

\paragraph{Token filtering}
Sign mismatches at critical positions occur throughout the response.
Over 80\% occur on ordinary content words, while transition words such as “Wait” account for less than 2\% (\appref{app:conflict-and-temp}).

\paragraph{Temperature scaling}
Changing the teacher's temperature can flip advantage signs without changing token rankings.
However, across temperatures from 0.5 to 1.5, Top-16 OPD with R1-Distill-7B leaves student performance near or below its initial level (\appref{app:conflict-and-temp}).

\subsection{Can We Recover OPD Gains by Keeping Only One Sign?}
\label{sec:pos-neg}

\paragraph{Distribution of advantage signs}
\figref[a]{fig:justrl-positive-negative-passk} shows that JustRL-1.5B assigns fewer negative signs than R1-Distill-7B overall, but more at critical positions (70\% vs. 59\%).
In multiple domains, negative signs are more common at critical positions than overall, especially for the effective teacher~(\appref{app:positive-negative}).

\paragraph{Keeping only one sign}
\figref[b]{fig:justrl-positive-negative-passk} shows that neither positive-only nor negative-only OPD restores OPD gains with R1-Distill-7B.
Both variants leave Pass@1 near the initial student's level and lower Pass@256 by about 3 pp.
However, with JustRL-1.5B, both variants improve Pass@1, and negative-only OPD even avoids the drop in Pass@256 observed under standard OPD (\appref{app:positive-negative}).

\paragraph{Summary}
Without a reference teacher, it remains difficult to determine which critical positions to mask, and none of the simple alternatives we tested recovered OPD gains with R1-Distill-7B.

%% file: sections/06_practical_mitigation.tex
\section{Can a Little RL Help When OPD with a Stronger Teacher Fails?}
\label{sec:practical-mitigation}

Our math experiments use a fully trained RL model (JustRL-1.5B, 4,380 steps) as the reference.
In practice, this raises a natural question: do we need to wait for RL training to finish, or do early checkpoints from an ongoing run already suffice?
Below we test early RL checkpoints both as masking references and as starting points for OPD.

\paragraph{Early RL checkpoints as references}
\figref{fig:cheap-rl-reference} shows that an early RL checkpoint can be nearly as useful for masking as the final checkpoint.
We repeat the masking experiment in~\secref{sec:sparse-bottleneck} and vary only the reference.
After 200 OPD steps, the student scores 41.9\% without masking and 55.7\% with the final reference.
The 400-step reference raises the score to 48.4\%, recovering nearly half this gain.
The 1,400-step reference raises it to 55.3\%, recovering 97\% of the gain.

Distilling from these early checkpoints onto the student yields gains comparable to OPD with masking (\appref{app:continued-rl}).
Since the 400-step checkpoint already outperforms the student (46.8\% vs.\ 43.1\%), we instead ask whether a stronger teacher can improve it further.
However, standard OPD with R1-Distill-7B lowers its score. 
Can we reverse this drop by masking with early RL updates?

{\setlength{\columnsep}{12pt}\setlength{\intextsep}{0pt}\begin{wrapfigure}[8]{r}{0.455\linewidth}
    \centering
    \includegraphics[width=\linewidth]{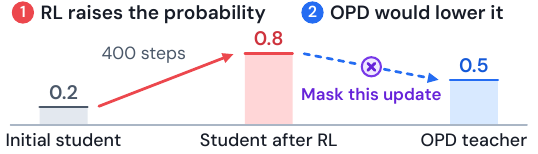}
    \captionsetup{skip=4pt}
    \caption{In this example, RL raised the token's probability at a critical position. We mask the OPD update that would lower it.}
    \label{fig:rl-opd-mask-example}
\end{wrapfigure}
\paragraph{OPD with masking improves the RL checkpoint}
\figref[a]{fig:rl-shift-continued-opd} compares OPD training dynamics and shows that with the ineffective teacher, the student's score drops under standard OPD but rises with masking.
We select the 20\% of positions where RL changed the sampled token's log probability the most and mask OPD updates that oppose this change (\figref{fig:rl-opd-mask-example}).
After 200 OPD steps, Macro Avg@16 drops from 46.8\% to 40.5\% without masking but rises to 50.4\% with masking. 
We observe that larger teachers, such as AceReason-Nemotron-14B, reach up to 52.2\% (\appref{app:rl-14b}).
For comparison, continuing RL from the same checkpoint yields 48.0\% at a similar cost in GPU-hours (\appref{mask_vs_rl}).
\par}

Relatedly, without an external teacher, following only the direction of early RL changes collapses training (0.4\%), whereas using those changes as update targets reaches 49.7\% (\appref{app:direct-rl-changes}).

\paragraph{Masking after OPD failure}
\figref[b]{fig:rl-shift-continued-opd} compares four strategies for continuing training after 50 steps of standard OPD, showing that masking recovers most of the performance lost during failed OPD.
We continue training for another 25 steps from the same model and optimizer state in all four runs.
Masking updates that oppose earlier RL raises the score from 42.4\% to 45.5\%, recovering 3.1 of the 4.4 points lost. 
The score barely changes with no mask or a random mask, while masking updates that agree with earlier RL lowers it to 36.0\% (\appref{app:midpoint-updates}).

%% file: sections/07_related_work.tex
\begingroup
\setlength{\parskip}{0pt}
\section{Related Work}
\label{related_work}

We summarize prior work in \tabref{tab:rw-signs} and discuss it in more detail in \appref{app:extended-related-work}.
\par\endgroup

\input{sections/rw_table}

\paragraph{Comparing teachers}
\citet{li2026rethinking} track teacher--student overlap in top-$K$ predictions.
\citet{Demystifying_On_Wang_2026} compare mean advantages on correct and incorrect student rollouts.
\citet{yang2026distilling} rank teachers before OPD by correlating teacher and student entropy across positions.

\paragraph{Token updates}
Some methods use teacher--student KL divergence to select positions~\citep{xu2026tip,wang2026teachability}.
Others use forward KL over the teacher's top-$K$ predictions when $A_t \leq 0$~\citep{jia2026asymmetric} or clip large negative advantages~\citep{ko2026relaxed}.
Prior work also tests OPD with sign-only advantages~\citep{xiao2026tvregulated,lin2026klfree}.
We ask whether sign mismatches at critical positions explain why the same student can learn less from a stronger teacher.

%% file: sections/rw_table.tex
\begin{table}[!ht]
\centering
\captionsetup{skip=4pt}
\caption{Key differences from prior work on OPD.}
\label{tab:rw-signs}
\footnotesize
\setlength{\tabcolsep}{0pt}
\renewcommand{\arraystretch}{1.00}
\newcommand{\rwyes}{\ding{51}}
\newcommand{\rwno}{\textcolor{black!36}{\ding{55}}}
\newcommand{\rwblank}{\textcolor{black!45}{--}}
\newcommand{\rwline}{\arrayrulecolor{black!32}\midrule[.35pt]\arrayrulecolor{black}}
\begin{tabular*}{\linewidth}{@{}l@{\extracolsep{\fill}}cc@{\extracolsep{0pt}}c@{\extracolsep{\fill}}cccc@{}}
\toprule
\multirow{2}{*}[-2.5pt]{\textbf{Study}} &
\multirow{2}{*}[-2.5pt]{\makebox[3em]{\makecell{\textbf{Stronger teacher,}\\\textbf{worse student}}\hspace{14pt}}} &
\multirow{2}{*}[-2.5pt]{\makecell{\textbf{Position}\\\textbf{selection}}} &
\multirow{2}{*}[-2.5pt]{\makecell{\textbf{Sign-only}\\\textbf{test}}} &
\multirow{2}{*}[-2.5pt]{\makecell{\textbf{Swapped}\\\textbf{across teachers}}} &
\multicolumn{2}{c}{\textbf{Mask on sign}} &
\multirow{2}{*}[-2.5pt]{\makecell{\textbf{RL update}\\\textbf{alignment}}}\\
\cmidrule{6-7}
& & & & & \textbf{Mismatch} & \textbf{Match} & \\
\midrule
Rethinking OPD~I \citep{li2026rethinking} & \rwyes & \rwblank & \rwno & \rwblank & \rwno & \rwno & \rwno\\
OPD+Clip \citep{Demystifying_On_Wang_2026} & \rwyes & \rwblank & \rwno & \rwblank & \rwno & \rwno & \rwno\\
ESC \citep{yang2026distilling} & \rwyes & \rwblank & \rwno & Entropy & \rwno & \rwno & \rwno\\
\rwline
TIP \citep{xu2026tip} & \rwno & Entropy, KL & \rwno & \rwblank & \rwno & \rwno & \rwno\\
TA-OPD \citep{wang2026teachability} & \rwno & KL, top-$K$ mass & \rwno & \rwblank & \rwno & \rwno & \rwno\\
AOPD \citep{jia2026asymmetric} & \rwno & $A_t \leq 0$ & \rwno & \rwblank & \rwno & \rwno & \rwno\\
REOPOLD \citep{ko2026relaxed} & \rwno & $A_t$, then entropy & \rwno & \rwblank & \rwno & \rwno & \rwno\\
\rwline
TV-OPD \citep{xiao2026tvregulated} & \rwno & \rwblank & \rwyes & \rwblank & \rwno & \rwno & \rwno\\
C-MOPD \citep{lin2026klfree} & \rwno & $|A_t|$ threshold & \rwyes & \rwblank & \rwyes\textsuperscript{*} & \rwno & \rwno\\
\midrule
\textbf{This work} & \rwyes & Top 20\% by $|A_t^R|$ & \rwyes & \textbf{Signs} & \rwyes & \rwyes & \rwyes\\
\bottomrule
\end{tabular*}
\par\smallskip
{\raggedright \rwyes~Reported, including ablations.\quad \rwno~Not reported.\quad
\textsuperscript{*}Only if the opposing teacher's $|A_t|$ reaches the threshold.\par}
\end{table}

%% file: sections/08_conclusion.tex
\section{Conclusion}

Across domains and model families, we find that stronger teachers can yield worse OPD outcomes.
Although OPD tolerates widespread random sign flips, mismatches in advantage signs at a few critical positions can account for much of the gap between effective and ineffective teachers.
When the stronger teacher lowers the student's score under standard OPD, masking just these mismatched updates can reverse the drop.
The student's own early RL checkpoint can serve as a reference for identifying which updates to mask, yielding nearly the same gain as the final checkpoint.
With masking, we can recover much of the lost performance without changing the ineffective teacher, and improve upon the checkpoint itself.
Thus, a high benchmark score can lead us to overestimate a teacher’s value in OPD, while a failed run can lead us to underestimate how much useful supervision the same teacher provides.

\section{Limitations}

Our experiments focus on reverse-KL OPD with $\le$14B open models on verifiable tasks.
Whether our findings extend to larger models, open-ended tasks, and other objectives remains unclear.
Although critical positions can be selected without a reference teacher, deciding which to mask remains challenging.
Our method also requires early student RL checkpoints, unavailable in distillation-only scenarios.
Finally, the causes of sign mismatches and the impact of teacher training recipes remain open~questions.

%% file: sections/appendix/A_experimental_details.tex
\section{Experimental Details}
\label{app:implementation}

\subsection{Experimental Setup}

\noindent
\begin{minipage}[t]{0.42\linewidth}
\vspace{0pt}
\captionof{table}{Training datasets by domain.}
\label{tab:training-datasets}
\footnotesize
\setlength{\tabcolsep}{3pt}
\begin{tabular*}{\linewidth}{@{}l@{\extracolsep{\fill}}l@{}}
\toprule
\textbf{Domain} & \textbf{Training dataset} \\
\midrule
Math & \makecell[l]{DAPO-Math-17K \\ {\scriptsize \citep{yu2025dapo}}} \\\addlinespace[10pt]
Code generation & \makecell[l]{Open-R1 Codeforces \\ {\scriptsize \citep{penedo2025codeforces}}} \\\addlinespace[10pt]
Instruction following & \makecell[l]{UltraData-SFT-2605 \\ {\scriptsize \citep{openbmb2026ultradatasft}}} \\\addlinespace[10pt]
Tool use & \makecell[l]{xLAM-function-calling-60K \\ {\scriptsize \citep{liu2024apigen}}} \\
\bottomrule
\end{tabular*}
\end{minipage}\hfill
\begin{minipage}[t]{0.56\linewidth}
\vspace{0pt}
\captionof{table}{Model abbreviations.}
\label{tab:model-abbreviations}
\footnotesize
\setlength{\tabcolsep}{3pt}
\begin{tabular*}{\linewidth}{@{}l@{\extracolsep{\fill}}l@{}}
\toprule
\textbf{Short name} & \textbf{Official name} \\
\midrule
\makecell[l]{R1-Distill \\ {\scriptsize \citep{Guo2025DeepSeekR1}}} & DeepSeek-R1-Distill-Qwen \\\addlinespace[2pt]
\makecell[l]{JustRL-1.5B \\ {\scriptsize \citep{he2025justrl}}} & JustRL-DeepSeek-1.5B \\\addlinespace[2pt]
\makecell[l]{Nemotron-1.5B \\ {\scriptsize \citep{zeng2026rlve}}} & \makecell[l]{Nemotron-Research-Reasoning-Qwen- \\ 1.5B-v2-RLVE} \\\addlinespace[2pt]
\makecell[l]{DeepScaleR-1.5B \\ {\scriptsize \citep{deepscaler2025}}} & DeepScaleR-1.5B-Preview \\\addlinespace[2pt]
\makecell[l]{OLMo-2-\textit{size}-\{SFT,Instruct\} \\ {\scriptsize \citep{olmo20242olmo2furious}}} & \makecell[l]{OLMo-2-\{0425,1124\}-\{1B,7B,13B\}-\\\{SFT,Instruct\}}\\
\bottomrule
\end{tabular*}
\end{minipage}\par

\paragraph{Training datasets}
\tabref{tab:training-datasets} shows our training datasets.

\paragraph{Model names}
\tabref{tab:model-abbreviations} maps the abbreviated model names used in this paper to their official names.
All other models keep their official names: UltraData-IF-1.5B~\citep{thinkingspace2026ultradataif}, Qwen2.5-Coder-1.5B-Instruct~\citep{hui2024qwen25coder}, Hammer2.1-1.5B/7B~\citep{lin2024hammer}, Polaris-7B-Preview~\citep{Polaris2025}, Light-R1-14B-DS~\citep{wen-etal-2025-light}, DeepCoder-14B~\citep{luo2025deepcoder}, AceReason-Nemotron-14B~\citep{NEURIPS2025_9fc2aa7f}, and ProRL-1.5B~\citep{liu2025prorl} and all Qwen3 models~\citep{yang2025qwen3technicalreport} as well.
\par

\paragraph{Setting}
\tabref{tab:experimental-setup} lists the detailed setting.

\begin{table}[!htb]
\centering
\footnotesize
\setlength{\tabcolsep}{2.5pt}
\renewcommand{\arraystretch}{1.15}
\setlength{\aboverulesep}{0.25ex}
\setlength{\belowrulesep}{0.25ex}
\captionsetup{position=top,skip=5pt}
\newcommand{\lowdot}{\textcolor{OPDCoralInk}{\raisebox{0.15ex}{\scriptsize$\bullet$}}\hspace{0.35em}}
\newcommand{\highdot}{\textcolor{OPDBlueInk}{\raisebox{0.15ex}{\scriptsize$\bullet$}}\hspace{0.35em}}
\newcommand{\nodot}{\phantom{\lowdot}}
\newcommand{\datatag}[1]{\makebox[2.45em][l]{\scriptsize\itshape\color{OPDMuted}#1}}
\newcommand{\grouprow}[1]{\multicolumn{4}{@{}>{\columncolor{OPDCardBackground}[0pt][0pt]}l@{}}{\hspace{3pt}\textit{\color{OPDReferenceInk}#1}}}
\caption{Experimental setup across domains and model families.
We distinguish weaker (\textcolor{OPDCoralInk}{$\bullet$}) and stronger (\textcolor{OPDBlueInk}{$\bullet$}) teachers by their own benchmark scores within each domain.}
\label{tab:experimental-setup}
\begin{tabular*}{\linewidth}{@{\extracolsep{\fill}} >{\bfseries}l l l l @{}}
\toprule
Domain & \textbf{Student} & \textbf{Teachers} & \textbf{Training Data / Benchmarks} \\
\midrule
\grouprow{Main settings\;{\normalfont\scriptsize\color{OPDMuted}(Qwen family)}} \\
\arrayrulecolor{white}\midrule\arrayrulecolor{black}
Math
  & R1-Distill-1.5B
  & \makecell[l]{\lowdot JustRL-1.5B\\\highdot R1-Distill-7B}
  & \makecell[l]{\datatag{Train:}DAPO-Math-17K\\\datatag{Test:}AIME24/25, AMC23} \\
\arrayrulecolor{OPDNeutralPale}\midrule\arrayrulecolor{black}
Code
  & R1-Distill-1.5B
  & \makecell[l]{\lowdot Nemotron-1.5B\\\highdot R1-Distill-7B}
  & \makecell[l]{\datatag{Train:}Open-R1 Codeforces\\\datatag{Test:}LiveCodeBench v6} \\
\arrayrulecolor{OPDNeutralPale}\midrule\arrayrulecolor{black}
\makecell[l]{Instruction\\following}
  & R1-Distill-1.5B
  & \makecell[l]{\lowdot UltraData-IF-1.5B\\\highdot R1-Distill-7B}
  & \makecell[l]{\datatag{Train:}UltraData-SFT-2605\\\datatag{Test:}Multi-IF} \\
\arrayrulecolor{OPDNeutralPale}\midrule\arrayrulecolor{black}
Tool use
  & Qwen2.5-Coder-1.5B-Instruct
  & \makecell[l]{\lowdot Hammer2.1-1.5B\\\highdot Hammer2.1-7B}
  & \makecell[l]{\datatag{Train:}xLAM-function-calling-60K\\\datatag{Test:}BFCL v3} \\
\midrule
\grouprow{Extended settings} \\
\arrayrulecolor{white}\midrule\arrayrulecolor{black}
\makecell[l]{Instruction\\following}
  & OLMo-2-1B-SFT
  & \makecell[l]{\lowdot OLMo-2-1B-Instruct\\\highdot OLMo-2-7B/13B-Instruct}
  & \makecell[l]{\datatag{Train:}UltraData-SFT-2605\\\datatag{Test:}Multi-IF} \\
\arrayrulecolor{OPDNeutralPale}\midrule\arrayrulecolor{black}
\makecell[l]{Math}
  & R1-Distill-7B
  & \makecell[l]{\lowdot Polaris-7B-Preview\\\highdot Light-R1-14B-DS}
  & \makecell[l]{\datatag{Train:}DAPO-Math-17K\\\datatag{Test:}AIME24/25, AMC23} \\
\arrayrulecolor{OPDNeutralPale}\midrule\arrayrulecolor{black}
\makecell[l]{Math}
  & R1-Distill-7B
  & \nodot DeepCoder-14B
  & \makecell[l]{\datatag{Train:}DAPO-Math-17K\\\datatag{Test:}AIME24/25, AMC23} \\
\arrayrulecolor{OPDNeutralPale}\midrule\arrayrulecolor{black}
\makecell[l]{Math}
  & Qwen3-1.7B
  & \makecell[l]{\lowdot Qwen3-4B\\\highdot Qwen3-4B-Thinking-2507}
  & \makecell[l]{\datatag{Train:}DAPO-Math-17K\\\datatag{Test:}AIME24/25, AMC23} \\
\arrayrulecolor{OPDNeutralPale}\midrule\arrayrulecolor{black}
\makecell[l]{Math}
  & JustRL-1.5B
  & \makecell[l]{\nodot R1-Distill-7B, Light-R1-14B-DS,\\\nodot AceReason-Nemotron-14B}
  & \makecell[l]{\datatag{Train:}DAPO-Math-17K\\\datatag{Test:}AIME24/25, AMC23} \\
\bottomrule
\end{tabular*}
\end{table}

\subsection{Training Details}
\label{app:algorithm}

\paragraph{Training setting}
We train the student with PyTorch FSDP~\citep{zhao2023pytorch} in veRL~\citep{sheng2025hybridflow} and generate synchronous rollouts with vLLM~\citep{kwon2023efficient}.
Each run uses one node with eight accelerators.
We use AdamW~\citep{loshchilov2019decoupled} and run forward and backward passes in BF16.
We use FP32 for master weights, gradient reduction, log-softmax, and entropy.
\tabref{tab:shared-training} and \tabref{tab:opd-training-settings} summarize the shared and domain-specific training settings, respectively.

\noindent
\begin{minipage}[t]{.365\linewidth}
\vspace{0pt}
\captionof{table}{Shared training settings.}
\label{tab:shared-training}
\footnotesize
\renewcommand{\arraystretch}{1.13}
\begin{tabular*}{\linewidth}{@{}l@{\extracolsep{\fill}}l@{}}
\toprule
\textbf{Setting} & \textbf{Value}\\
\midrule
Optimizer & AdamW\\
Learning rate & $10^{-6}$\\
Warmup steps & 0\\
Weight decay & 0.01\\
Max gradient norm & 1.0\\
\midrule
Student temperature & 1.0\\
Student top-$p$ & 1.0\\
Teacher temperature & 1.0\\
\midrule
Prompt order & Fixed\\
Training seed & 42\\
\bottomrule
\end{tabular*}
\end{minipage}\hfill
\begin{minipage}[t]{.61\linewidth}
\vspace{0pt}
\captionof{table}{Domain-specific training settings.}
\label{tab:opd-training-settings}
\footnotesize
\setlength{\tabcolsep}{0pt}
\renewcommand{\arraystretch}{1.13}
\begin{tabular*}{\linewidth}{@{\extracolsep{\fill}}lcccc@{}}
\toprule
\textbf{Setting} & \textbf{Math}\textsuperscript{a} & \textbf{Math}\textsuperscript{b} & \textbf{Code / IF} & \textbf{Tool use}\\
\midrule
Responses per prompt & 4 & 4 & 1 & 1\\
Mini-batch (prompts) & 64 & 16 & 64 & 64\\
Updates per step & 1 & 4 & 1 & 1\\
Training steps & 200 & 200 & 300 & 300\\
Total rollouts & 51,200 & 51,200 & 19,200 & 19,200\\
\midrule
Max prompt tokens & 1,024 & 1,024 & 4,096 & 4,096\\
Max response tokens & 7,168 & 7,168 & 7,168 & 2,048\\
Eval. interval (steps) & 20 & 20 / 25 & 20 & 20\\
\bottomrule
\end{tabular*}
\par\smallskip\scriptsize\raggedright
\textsuperscript{a} Top-16 / Full-vocab OPD. \quad \textsuperscript{b} Sampled-token / Top-64 OPD.\par
For instruction following (IF), OLMo-2 uses a 4,096-token context with up to 2,048 prompt tokens and 2,047 response tokens.
\end{minipage}\par

\paragraph{Loss aggregation}
Following \citet{fu2026rethinkingii}, we average the loss over all valid response tokens. Masked tokens contribute zero loss but still count toward the denominator.

\paragraph{Advantage clipping}
For sampled-token OPD, we floor both teacher and student log probabilities at \(-10\) and clip their difference to \([-10,10]\). For Top-16, Top-64, and full-vocabulary OPD, we use unclipped FP32 log probabilities. We also use unclipped log probabilities to identify critical positions.

\paragraph{Rollout correction}
For code generation, instruction following, and tool use, we correct for differences between training and rollout probabilities by weighting each sampled token's loss by
$\operatorname{sg}\!\left[\min\!\left(\frac{\pi_{\mathrm{old}}}{\pi_{\mathrm{rollout}}},5\right)\right]$.
where \(\pi_{\mathrm{old}}\) and \(\pi_{\mathrm{rollout}}\) are the token probabilities computed by the training model before the update and by vLLM during generation, respectively. 
We omit this correction in Top-16 and full-vocabulary OPD.

\subsection{Evaluation Details}
\label{app:evaluation}

\paragraph{Evaluation setting}
\tabref{tab:opd-evaluation-settings} summarizes the evaluation details across all six benchmarks.

\begin{table}[!htb]
\centering
\caption{Evaluation details.}
\label{tab:opd-evaluation-settings}
\small
\setlength{\tabcolsep}{0pt}
\renewcommand{\arraystretch}{1.0}
\begin{tabular*}{\linewidth}{@{\extracolsep{\fill}}lccccl@{}}
\toprule
\textbf{Benchmark} & \textbf{Samples} & \textbf{Temperature} & \textbf{Top-$p$} & \textbf{Max Tokens} & \textbf{Metric} \\
\midrule
AIME24/25, AMC23 & 16 / 256 & 0.7\rlap{\textsuperscript{$\dagger$}} & 0.95 & 31,744 & Avg@16 / Macro Pass@$k$ \\
LiveCodeBench v6 & 3          & 0.6 & 0.95 & 65,536 & Avg@3 \\
Multi-IF         & 1 per turn & 0.6 & 0.95 & 16,384\rlap{\textsuperscript{$\ddagger$}} & Third-turn mean \\
BFCL v3          & 8          & 0.7 & 0.90 & 4,096  & Avg@8 \\
\bottomrule
\end{tabular*}
\par\smallskip\scriptsize\raggedright
\textsuperscript{$\dagger$}Qwen3 math runs use temperature 0.6. \quad
\textsuperscript{$\ddagger$}OLMo-2 caps each turn at 1,024 tokens.
\end{table}

\paragraph{Benchmarks} Avg@$n$ denotes mean accuracy over $n$ samples per problem.
\begin{itemize}
    \item \textbf{Math.} On AIME24~\citep{maa2024aime}, AIME25~\citep{opencompass2025opencompass}, and AMC23~\citep{mathai2025amc23}, we prompt for boxed answers and grade them with a rule-based verifier. Macro~Avg@16 averages Avg@16 equally across the three benchmarks. 
    In \secref{sec:pos-neg} and \appref{app:positive-negative}, we additionally compute Macro~Pass@$k$ using $n = 256$ samples per problem and the unbiased estimator $1 - \binom{n-c}{k}/\binom{n}{k}$~\citep{chen2021evaluating} for $c$ correct answers (defined as $1$ when $n - c < k$).
    \item \textbf{Code.} We score LiveCodeBench v6~\citep{jain2025livecodebench} programs with the official evaluator.
    \item \textbf{Instruction following.} On Multi-IF~\citep{he2024multiif}, we score the third turn conditioned on prior turns by averaging strict and loose prompt- and instruction-level accuracy within each language, then averaging equally across all eight languages.
    \item \textbf{Tool use.} On BFCL v3~\citep{patil2025bfcl}, we evaluate 1,258 items across \texttt{simple}, \texttt{multiple}, \texttt{parallel}, \texttt{parallel\_multiple}, and \texttt{live\_simple} with the official matcher.
\end{itemize}

\paragraph{Variation across runs}
Even with a fixed random seed and data order, BF16 training and on-policy vLLM rollouts cause scores on the math benchmarks to vary by about 1~pp across runs.
For fair comparisons, we pair each ablation with a standard OPD baseline using the same batches.
On BFCL v3, where the gap between teachers is smaller, we average results over three random seeds (42, 43, and 44), evaluating 10,064 generations per checkpoint per seed (\appref{app:tool-multiseed}).

\subsection{OPD Training Protocols}
\label{app:protocol-map}

\paragraph{Token-level estimators}
Let \(A_t(v)=\log\pi_T(v\mid h_t)-\log\pi_\theta(v\mid h_t)\) and let \(\mathcal V_K\) contain the student's \(K\) most probable tokens. The three estimators of the expectation in \equationref{eq:distillation-advantage} correspond to the following losses, with \(h_t\) omitted for brevity:
\begin{equation}
\begin{aligned}
\ell_t^{\mathrm{Full}}(\theta)
&=-\sum_{v\in\mathcal V}
\operatorname{sg}[\pi_\theta(v)A_t(v)]\log\pi_\theta(v),\\
\ell_t^{\mathrm{Top}\text{-}K}(\theta)
&=-\sum_{v\in\mathcal V_K}
\operatorname{sg}[\tilde\pi_\theta(v)A_t(v)]\log\pi_\theta(v),\\
\ell_t^{\mathrm{Sampled}}(\theta)
&=-\operatorname{sg}[A_t(y_t)]\log\pi_\theta(y_t),
\quad y_t\sim\pi_\theta(\cdot\mid h_t).
\end{aligned}
\label{eq:opd-estimators}
\end{equation}
Here \(\operatorname{sg}\) denotes stop-gradient. For Top-\(K\) OPD, we renormalize only the student weights in FP32, \(\tilde\pi_\theta(v)=\pi_\theta(v)/\sum_{u\in\mathcal V_K}\pi_\theta(u)\). Both \(A_t(v)\) and \(\log\pi_\theta(v)\) use the full vocabulary.
Advantage clipping and rollout correction are described in \appref{app:algorithm}.

\paragraph{Advantage magnitudes and total variation distance}
To vary the magnitude while preserving the sign, we replace each advantage $A$ with $c\,\operatorname{sign}(A)$ for $c>0$.
In Top-16 OPD (\figref[a--b]{fig:sign-magnitude}), we vary $c$ from $0.1$ to $1.6$ to test whether differences in advantage magnitudes explain the gap between teachers.
In sampled-token probes, we use unit magnitudes ($c=1$) by default.
This lets us test which positions matter without giving more weight to tokens with larger advantage magnitudes.

For sampled-token OPD, the unit-magnitude update has a direct connection to total variation (TV) distance~\citep{xiao2026tvregulated}.
At a fixed prefix $h_t$, let $D_{\mathrm{TV}}=\tfrac12\sum_{v\in\mathcal V}|\pi_\theta(v)-\pi_T(v)|$.
Before log-probability flooring or sign interventions, $s_t(v)=\operatorname{sign}(A_t(v))=\operatorname{sign}(\pi_T(v)-\pi_\theta(v))$.
Differentiating $D_{\mathrm{TV}}$ and using $\nabla_\theta\pi_\theta=\pi_\theta\nabla_\theta\log\pi_\theta$ gives, almost everywhere,
\begin{equation}
    -\nabla_\theta D_{\mathrm{TV}}\!\left(
        \pi_\theta(\cdot\mid h_t), \pi_T(\cdot\mid h_t)
    \right)
    =
    \frac{1}{2}
    \mathbb{E}_{y_t\sim\pi_\theta(\cdot\mid h_t)}\!\left[
        s_t(y_t)\nabla_\theta\log\pi_\theta(y_t\mid h_t)
    \right].
    \label{eq:tv-identity}
\end{equation}
Thus, with unmodified signs, the expected unit-magnitude update at $h_t$ equals $-2\nabla_\theta D_{\mathrm{TV}}$.

\paragraph{Consistency across protocols}
On math, R1-Distill-1.5B scores higher with JustRL-1.5B than with R1-Distill-7B under Top-16, sampled-token, and full-vocabulary OPD.
Swapping the two teachers' advantage signs while keeping their magnitudes fixed swaps their outcomes under all three estimators (\figref[c--e]{fig:sign-magnitude}, \figref{fig:sign-magnitude-full}).
In sampled-token OPD, changing from original to unit magnitudes raises the student's score from 56.22\% to 60.33\% with JustRL-1.5B and lowers it from 43.87\% to 41.91\% with R1-Distill-7B (\figref[d]{fig:sign-magnitude}, \figref[b]{fig:probing-protocol}).
For R1-Distill-7B, masking mismatched signs gives similar gains under original (+13.0~pp) and unit (+13.8~pp) magnitudes (\figref[c]{fig:probing-ablations}).

\paragraph{OPD protocols by figure and table}
\tabref{tab:protocol-map} lists the detailed protocols.

\begin{table}[!htb]
\centering
\caption{OPD protocols. Top-$K$ uses $K=16$ unless marked otherwise.}
\label{tab:protocol-map}
\small
\setlength{\tabcolsep}{3.4pt}
\renewcommand{\arraystretch}{1.15}
\OPDLinkUnderlinefalse
\begin{tabularx}{\textwidth}{@{} l l >{\raggedright\arraybackslash}X @{}}
\toprule
\textbf{Estimator} & \textbf{Magnitude} & \textbf{Figures / Tables} \\
\midrule
\textbf{Full-vocabulary}
  & Original
  & \figref[a--b]{fig:1}, \figref[e]{fig:sign-magnitude}, \figref{fig:sign-magnitude-full}~--~Full-vocabulary OPD \\
\arrayrulecolor{OPDNeutralPale}\midrule\arrayrulecolor{black}
\multirow[t]{2}{*}{\textbf{Top-$K$}}
  & Original
  & \figref[a]{fig:teacher-reversal2}, \figref[c]{fig:sign-magnitude}, \figref[b]{fig:justrl-positive-negative-passk}, \figref{fig:math-inversion-per-benchmark}, \figref{fig:sign-magnitude-full}~--~Top-16 OPD, \figref{fig:overlap-continuation-performance} ($K=64$), \figref{fig:teacher-temperature}, \figref[a--b]{fig:r1-7b-polarity}, \tabref{tab:main-exact-results}~--~Math \\
\arrayrulecolor{OPDNeutralPale}\cmidrule(l){2-3}\arrayrulecolor{black}
  & \makecell[tl]{Constant $c\in[0.1,1.6]$}
  & \figref[a--b]{fig:sign-magnitude} \\
\arrayrulecolor{OPDNeutralPale}\midrule\arrayrulecolor{black}
\multirow[t]{2}{*}{\textbf{Sampled-token}}
  & Original
  & \figref[c]{fig:1}, \figref[b--d]{fig:teacher-reversal2}, \figref[d]{fig:sign-magnitude}, \figref{fig:sign-robustness}, \figref[b--c]{fig:disputed-credit-removal},\newline \figref[d]{fig:disputed-credit-removal}~--~Code and IF, \figref[c]{fig:probing-ablations}~--~Original, \figref{fig:olmo2-qwen3-inversion},\newline \figref{fig:sign-magnitude-full}~--~Sampled-token OPD, \figref{fig:cross-domain-soul-swap}, \figref{fig:math-sign-flips-per-benchmark}, \figref{fig:cross-domain-probing},\newline \figref{fig:tool-multiseed}, \figref{fig:gradient-alignment-swap}, \figref{fig:gradient-alignment-probing}, \tabref{tab:tool-sign-flip-checkpoints}, \tabref{tab:cross-domain-probing}~--~Code and IF,\newline \tabref{tab:main-exact-results}~--~7B student, Code, IF, Tool use, \tabref{tab:tool-multiseed} \\
\arrayrulecolor{OPDNeutralPale}\cmidrule(l){2-3}\arrayrulecolor{black}
  & Unit ($c=1$)
  & \figref[d]{fig:1}, \figref{fig:position-importance}, \figref{fig:probing-protocol}, \figref[a]{fig:disputed-credit-removal}, \figref[d]{fig:disputed-credit-removal}~--~Math, \figref[a--b]{fig:probing-ablations}, \figref[c]{fig:probing-ablations}~--~Unit, \figref[d]{fig:probing-ablations}, \figref{fig:cheap-rl-reference}, \figref{fig:rl-shift-continued-opd}, \figref{fig:tool-multiseed-probes}, \figref{fig:inside-outside-sign-exchange}, \figref{fig:uncertainty-controls}, \figref{fig:selector-magnitude}, \figref{fig:ratio-sensitivity}, \figref[c]{fig:r1-7b-polarity}, \figref{fig:rl-14b}, \tabref{tab:within-set-masking}, \tabref{tab:cross-domain-probing}~--~Math, Tables~\ref{tab:reverse-saturation}--\ref{tab:within-set-zeroing}, \tabref{tab:tool-multiseed-probes}, \tabref{tab:early-rl-budget}~--~OPD \\
\bottomrule
\end{tabularx}
\end{table}

\subsection{Advantage Sign Probing Algorithm}
\label{app:probing-protocol}

\begin{algorithm}[!h]
\caption{Sampled-token advantage sign probing (\secref{sec:sign-probing} and \secref{sec:sparse-bottleneck}). Each batch uses the current student \texttt{pi\_theta}, probed teacher \texttt{pi\_T}, and reference teacher \texttt{pi\_R}. Defaults are \texttt{ratio} $=0.2$ and \texttt{unit\_magnitude} $=$ \texttt{True}.}
\label{alg:sign-probing}
\begin{lstlisting}[style=probepython,basicstyle=\linespread{0.92}\fontsize{8.4}{9.8}\selectfont\ttfamily\color{OPDReferenceInk!85!black},emph={rollout_batches,token_log_probs,top_positions,random_subset,update_student}]
for batch in rollout_batches(pi_theta):
    log_p, log_T, log_R = token_log_probs(pi_theta, pi_T, pi_R, batch)
    A_T, A_R = log_T - log_p, log_R - log_p  # unclipped gaps for ranking and signs
    S = top_positions(A_R.abs(), batch.valid, ratio)  # 1. select positions
    M = batch.valid & (A_T * A_R < 0)
    D = S & M
    if selection == "random":  # sample uniformly without replacement
        if probe in ("flip", "flip rest"): S = random_subset(batch.valid, S.sum())
        elif probe in ("mask", "replace"):  # match counts by sign of A_T
            D_pos = random_subset(M & (A_T > 0), (D & (A_T > 0)).sum())
            D_neg = random_subset(M & (A_T < 0), (D & (A_T < 0)).sum())
            D = D_pos | D_neg
    native = (log_T.clamp_min(-10) - log_p.clamp_min(-10)).clamp(-10, 10)
    w = A_T.sign() if unit_magnitude else native  # 2. signed update weights
    if probe == "flip": w[S] *= -1  # 3. apply probe
    elif probe == "flip rest": w[batch.valid & ~S] *= -1
    elif probe == "mask": w[D] = 0
    elif probe == "replace": w[D] = w[D].abs() * A_R[D].sign()
    update_student(pi_theta, batch, w.detach())
\end{lstlisting}
\end{algorithm}

%% file: sections/appendix/B_advantage_sign_details.tex
\section{The Role of Advantage Signs in OPD}
\label{app:extended-main-results}

\subsection{When Do Stronger Teachers Yield Worse Students?}
\label{app:detailed-results}

\begin{table}[!h]
\centering
\caption{Teacher and student scores (\%) across all four domains and both model families.
Parentheses and $\Delta$ show changes from the initial student in percentage points.}
\label{tab:main-exact-results}
\small
\setlength{\tabcolsep}{3pt}
\renewcommand{\arraystretch}{1.05}
\noindent\makebox[\linewidth][l]{\textbf{(a)} \emph{Qwen family, main settings}}\par\nobreak
\begin{tabular*}{\linewidth}{@{\extracolsep{\fill}}llcccr@{\extracolsep{0pt}\hspace{3pt}}l@{\extracolsep{\fill}}r@{\extracolsep{0pt}\hspace{3pt}}l@{}}
\toprule
\multirow{2}{*}{\textbf{Domain}} & \multirow{2}{*}{\textbf{Benchmark}} & \multirow{2}{*}{\shortstack{\textbf{Initial}\\\textbf{Student}}} & \multicolumn{2}{c}{\textbf{Teacher Score}} & \multicolumn{4}{c}{\textbf{Student after OPD}} \\
\cmidrule(lr){4-5} \cmidrule(l){6-9}
 & & & \textbf{Weaker} & \textbf{Stronger} & \multicolumn{2}{c}{\textbf{From Weaker}} & \multicolumn{2}{c}{\textbf{From Stronger}} \\
\midrule
\multirow{3}{*}{Math}
 & AIME24           & 33.75 & 52.71 & 56.67 & \textbf{44.58} & \scriptsize{\textcolor{OPDCoralInk}{($+10.83$)}} & 23.13 & \scriptsize{\textcolor{OPDBlueInk}{($-10.62$)}} \\
 & AIME25           & 24.58 & 39.38 & 41.46 & \textbf{37.29} & \scriptsize{\textcolor{OPDCoralInk}{($+12.71$)}} & 27.08 & \scriptsize{\textcolor{OPDCoralInk}{($+2.50$)}} \\
 & AMC23            & 70.94 & 91.25 & 91.88 & \textbf{83.59} & \scriptsize{\textcolor{OPDCoralInk}{($+12.65$)}} & 74.84 & \scriptsize{\textcolor{OPDCoralInk}{($+3.90$)}} \\
\arrayrulecolor{OPDNeutralPale}\midrule\arrayrulecolor{black}
Code                  & LiveCodeBench v6 & 20.19 & 31.24 & 33.52 & \textbf{30.48} & \scriptsize{\textcolor{OPDCoralInk}{($+10.29$)}} & 18.86 & \scriptsize{\textcolor{OPDBlueInk}{($-1.33$)}} \\
Instruction following & Multi-IF         & 22.35 & 29.74 & 35.98 & \textbf{27.66} & \scriptsize{\textcolor{OPDCoralInk}{($+5.31$)}}  & 19.70 & \scriptsize{\textcolor{OPDBlueInk}{($-2.65$)}} \\
Tool use              & BFCL v3          & 71.16 & 79.72 & 85.83 & \textbf{81.43} & \scriptsize{\textcolor{OPDCoralInk}{($+10.27$)}} & 80.99 & \scriptsize{\textcolor{OPDCoralInk}{($+9.83$)}} \\
\arrayrulecolor{OPDNeutralPale}\midrule\arrayrulecolor{black}
\multicolumn{2}{@{}l}{\textbf{Macro Average (6 benchmarks)}} & 40.50 & 54.01 & 57.56 & \textbf{50.84} & \scriptsize{\textcolor{OPDCoralInk}{($+10.34$)}} & 40.77 & \scriptsize{\textcolor{OPDCoralInk}{($+0.27$)}} \\
\multicolumn{2}{@{}l}{\textbf{Domain Average (4 domains)}}   & 39.20 & 50.45 & 54.67 & \textbf{48.68} & \scriptsize{\textcolor{OPDCoralInk}{($+9.48$)}}  & 40.31 & \scriptsize{\textcolor{OPDCoralInk}{($+1.11$)}} \\
\bottomrule
\end{tabular*}\par\medskip
\noindent\makebox[\linewidth][l]{\textbf{(b)} \emph{Qwen family, R1-Distill-7B student on math}}\par\nobreak
\begin{tabular*}{\linewidth}{@{\extracolsep{\fill}}lcccr@{\extracolsep{0pt}\hspace{3pt}}l@{\extracolsep{\fill}}r@{\extracolsep{0pt}\hspace{3pt}}l@{}}
\toprule
\multirow{2}{*}{\textbf{Benchmark}} & \multirow{2}{*}{\shortstack{\textbf{Initial}\\\textbf{Student}}} & \multicolumn{2}{c}{\textbf{Teacher Score}} & \multicolumn{4}{c}{\textbf{Student after OPD}} \\
\cmidrule(lr){3-4} \cmidrule(l){5-8}
 & & \textbf{Weaker} & \textbf{Stronger} & \multicolumn{2}{c}{\textbf{From Weaker}} & \multicolumn{2}{c}{\textbf{From Stronger}} \\
\midrule
AIME24 & 56.67 & 70.00 & 72.92 & \textbf{67.29} & \scriptsize{\textcolor{OPDCoralInk}{($+10.62$)}} & 55.42 & \scriptsize{\textcolor{OPDBlueInk}{($-1.25$)}} \\
AIME25 & 41.46 & 48.13 & 58.96 & \textbf{49.79} & \scriptsize{\textcolor{OPDCoralInk}{($+8.33$)}} & 38.75 & \scriptsize{\textcolor{OPDBlueInk}{($-2.71$)}} \\
AMC23  & 91.88 & 94.38 & 95.63 & \textbf{93.44} & \scriptsize{\textcolor{OPDCoralInk}{($+1.56$)}} & 90.78 & \scriptsize{\textcolor{OPDBlueInk}{($-1.10$)}} \\
\arrayrulecolor{OPDNeutralPale}\midrule\arrayrulecolor{black}
\textbf{Macro Average} & 63.33 & 70.83 & 75.83 & \textbf{70.17} & \scriptsize{\textcolor{OPDCoralInk}{($+6.84$)}} & 61.65 & \scriptsize{\textcolor{OPDBlueInk}{($-1.68$)}} \\
\bottomrule
\end{tabular*}\par\medskip
\par\noindent\makebox[\linewidth][l]{\footnotesize Weaker teacher: Polaris-7B-Preview. \quad Stronger teacher: Light-R1-14B-DS.}\par\medskip
\noindent\makebox[\linewidth][l]{\textbf{(c)} \emph{OLMo-2 family, OLMo-2-1B-SFT student on Multi-IF}}\par\nobreak
\begin{tabular*}{\linewidth}{@{\extracolsep{\fill}}lcccc@{}}
\toprule
\textbf{Teacher} & \textbf{Teacher Score} & \textbf{Initial Student} & \textbf{Student after OPD} & \textbf{$\Delta$ (pp)} \\
\midrule
OLMo-2-1B-Instruct & 25.10 & 17.76 & \textbf{25.42} & \textcolor{OPDCoralInk}{$+7.66$} \\
OLMo-2-7B-Instruct & 36.06 & 17.76 & 21.51 & \textcolor{OPDCoralInk}{$+3.75$} \\
OLMo-2-13B-Instruct & 41.88 & 17.76 & 22.28 & \textcolor{OPDCoralInk}{$+4.52$} \\
\bottomrule
\end{tabular*}
\end{table}

\begin{figure}[!h]
    \centering
    \includegraphics[width=\linewidth]{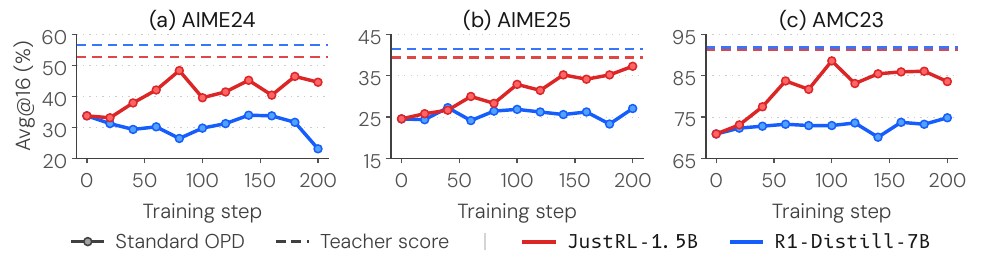}
    \caption{Math results for \figref[a]{fig:teacher-reversal2} (R1-Distill-1.5B, Top-16 OPD).}
    \label{fig:math-inversion-per-benchmark}
\end{figure}

\begin{figure}[!t]
    \centering
    \includegraphics[width=\linewidth]{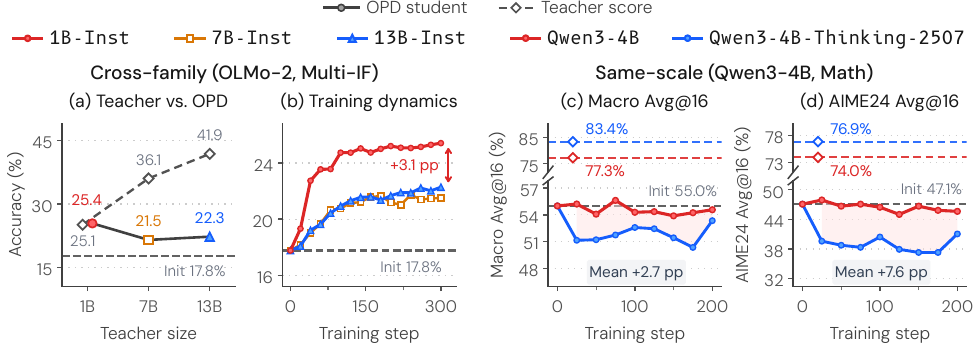}
    \caption{More validation.
    (a--b)~Multi-IF scores for OLMo-2-1B-SFT with three OLMo-2 teachers.
    (c--d)~Math scores for Qwen3-1.7B with two 4B teachers.}
    \label{fig:olmo2-qwen3-inversion}
\end{figure}

\paragraph{Results on individual benchmarks}
\tabref[a]{tab:main-exact-results} shows that the student scores higher with the weaker teacher on all six benchmarks.
\figref{fig:math-inversion-per-benchmark} shows how the student's scores change during training on the three math benchmarks.
From step~100 onward, R1-Distill-1.5B scores higher with JustRL-1.5B than with R1-Distill-7B at every evaluation on all three benchmarks.

\paragraph{Results with a larger student}
\tabref[b]{tab:main-exact-results} shows what happens when R1-Distill-7B becomes the student.
The stronger teacher, Light-R1-14B-DS~\citep{wen-etal-2025-light}, scores higher than the weaker teacher, Polaris-7B-Preview~\citep{Polaris2025}, on all three math benchmarks.
However, R1-Distill-7B scores higher on all three benchmarks with Polaris-7B-Preview than with Light-R1-14B-DS.

\paragraph{Results on another model family}
\figref[a]{fig:olmo2-qwen3-inversion} shows similar results in the OLMo-2 family.
On Multi-IF, all three OLMo-2 teachers improve the same OLMo-2-1B-SFT~\citep{olmo20242olmo2furious} student over its initial score of 17.76\%.
Although OLMo-2-1B-Instruct scores lower than the other teachers, it yields the highest student score after OPD.

\paragraph{Does teacher size explain the performance gap?}
In both math experiments above, the stronger teacher also has more parameters.
\figref[c--d]{fig:olmo2-qwen3-inversion} compares two 4B teachers with the same Qwen3-1.7B~\citep{yang2025qwen3technicalreport} student.
Qwen3-4B-Thinking-2507 scores higher than Qwen3-4B.
Yet the student scores higher with Qwen3-4B on both measures at every evaluation in OPD.
Meanwhile, we observed that the two teachers assign opposite advantage signs to roughly a quarter of the sampled tokens at initialization.

\subsection{Sign Swaps Between Teachers}
\label{app:soul-swap-breakdown}

\begin{figure}[!h]
    \centering
    \includegraphics[width=\linewidth]{
        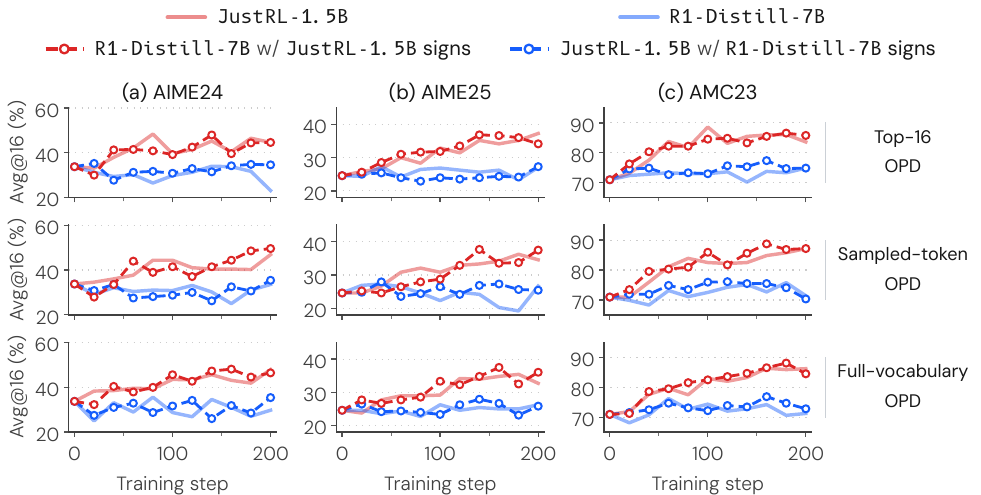
    }
    \caption{Swapping advantage signs between JustRL-1.5B and R1-Distill-7B on math.
    Rows show Top-16, sampled-token, and full-vocabulary OPD on R1-Distill-1.5B.}
    \label{fig:sign-magnitude-full}
\end{figure}

\paragraph{Results on individual benchmarks}
\figref{fig:sign-magnitude-full} shows that swapping advantage signs swaps the two teachers' OPD outcomes across all benchmarks and variants.

\begin{figure}[!h]
    \centering
    \includegraphics[width=0.92\linewidth]{
        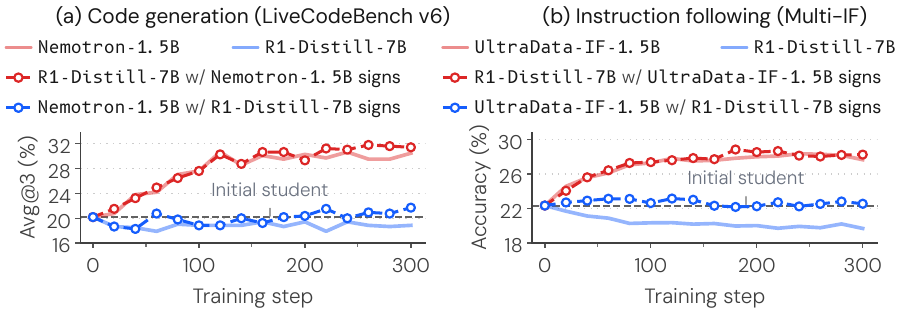
    }
    \caption{We keep each teacher's advantage magnitudes fixed and swap signs between R1-Distill-7B and (a)~Nemotron-1.5B on code generation or (b)~UltraData-IF-1.5B on instruction following.}
    \label{fig:cross-domain-soul-swap}
\end{figure}

\paragraph{Code generation and instruction following}
We observe the same phenomenon in these domains (\figref{fig:cross-domain-soul-swap}).
After OPD, keeping R1-Distill-7B's magnitudes and using Nemotron-1.5B's signs yields 31.43\% on LiveCodeBench v6, close to the 30.48\% obtained with Nemotron-1.5B.
On Multi-IF, using UltraData-IF-1.5B's signs yields 28.25\%, compared with 27.66\% under standard OPD with UltraData-IF-1.5B (\tabref{tab:main-exact-results}).
In both domains, switching to R1-Distill-7B's signs causes the student's score to fluctuate around its initial level, similar to R1-Distill-7B OPD.

\paragraph{Results with a larger student}
With R1-Distill-7B as the student, keeping Light-R1's magnitudes and using Polaris's signs raises Macro Avg@16 from 61.65\% to 69.79\%.
Keeping Polaris's magnitudes and using Light-R1's signs lowers it from 70.17\% to 63.25\%.

\paragraph{Results on another model family}
Keeping OLMo-2-7B-Instruct's magnitudes and replacing its signs with those of OLMo-2-1B-Instruct raises the student's Multi-IF score from 21.51\% to 25.19\%.
Standard OPD with the 1B teacher yields 25.42\% (\tabref{tab:main-exact-results}).

\subsection{The 50\% Threshold for Random Sign Flips}
\label{app:tool-sign-flips}

\begin{figure}[!h]
    \centering
    \includegraphics[width=\linewidth]{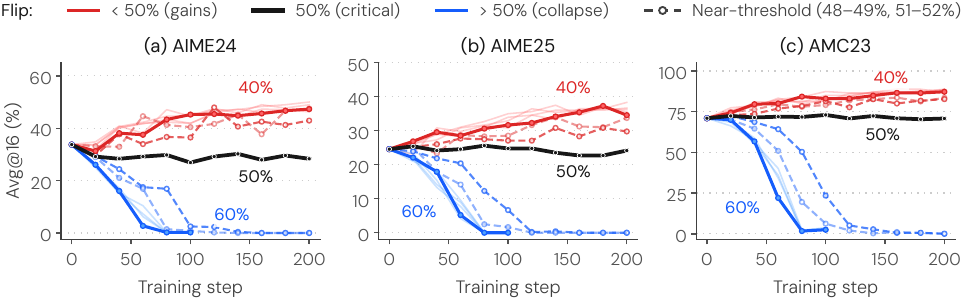}
    \caption{Math results under random sign flips.}
    \label{fig:math-sign-flips-per-benchmark}
\end{figure}

\paragraph{Results on each math benchmark}
The student still improves on AIME24, AIME25, and AMC23 when we randomly flip 49\% of the teacher's nonzero advantage signs (\figref{fig:math-sign-flips-per-benchmark}).
On all three benchmarks, accuracy stays near its initial level at a flip rate of 50\% and collapses at 51\%.

\paragraph{What changes at 50\%?}
Fix a batch of student rollouts and let $g_t$ denote the contribution of token $y_t$ to the batch gradient before clipping.
We flip each nonzero advantage sign with probability $q$ while keeping its magnitude fixed (\secref{sec:sign-noise-cliff}). A flip changes $g_t$ to $-g_t$, so the expected contribution after flipping is
\[
    \mathbb{E}[\tilde{g}_t] = (1-q)g_t - qg_t = (1-2q)g_t.
\]
Summing over tokens, the expected batch gradient points in the original direction below 50\%, vanishes at 50\%, and points in the opposite direction above 50\%.

\paragraph{What does this imply for training?}
At 49\%, many useful updates cancel out, leaving only 2\% of the original signal. 
Because AdamW rescales updates by the gradient's size, a tiny signal does not just make training slower.
It lets the random noise in each mini-batch dominate the updates. 
At 50\%, no useful signal remains, so the model keeps moving randomly from batch to batch instead of learning.

\paragraph{Tool use near the 50\% threshold}
\figref[d]{fig:sign-robustness} shows that, on BFCL v3, accuracy fluctuates at a 50\% flip rate but falls to zero at 51\% and 52\%.
\tabref{tab:tool-sign-flip-checkpoints} shows how quickly the three runs diverge when we distill Qwen2.5-Coder-1.5B-Instruct from Hammer2.1-1.5B.
Accuracy falls to zero by step 60 at a 52\% flip rate and by step 120 at 51\%, while it remains at 64.54\% at step 120 at 50\%.

\begin{table}[!h]
    \centering
    \caption{BFCL v3 scores (Avg@8, \%) when we randomly flip 50\%, 51\%, or 52\% of the signs.}
    \label{tab:tool-sign-flip-checkpoints}
    \small
    \setlength{\tabcolsep}{0pt}
    \renewcommand{\arraystretch}{1.12}
    \begin{tabular*}{\linewidth}{@{\extracolsep{\fill}}lcccccccc@{}}
        \toprule
        \multirow{2}{*}{\textbf{Flip Rate}} & \multicolumn{8}{c}{\textbf{Training Step}} \\
        \cmidrule(l){2-9}
        & 20 & 40 & 60 & 80 & 100 & 120 & $\cdots$ & 300 \\
        \midrule
        50\% & 52.45 & 51.30 & 66.14 & 71.02 & 65.52 & 64.54 & $\cdots$ & \textbf{27.87} \\
        51\% & 71.00 & 67.91 & 69.95 & 57.91 & 0.01 & \textbf{0.00} & $\cdots$ & 0.00 \\
        52\% & 67.56 & 9.18 & \textbf{0.00} & 0.00 & 0.00 & 0.00 & $\cdots$ & 0.00 \\
        \bottomrule
    \end{tabular*}
\end{table}

%% file: sections/appendix/C_probing_results.tex
\section{Identifying Critical Positions}
\label{app:ablations}

\subsection{Partial Recovery under Sign Flips}
\label{app:flip-recovery}

In \figref[b]{fig:position-importance}, from step 25 to step 75, math accuracy recovers from 3.82\% to 33.04\% despite persistent sign flips at critical positions.
One reason is that the gradient at these positions becomes smaller over time. With unit magnitudes, the gradient on the sampled token's logit has magnitude $w_t=1-\pi_\theta(y_t\mid h_t)$.
As $\pi_\theta(y_t \mid h_t)$ gets closer to 1, $w_t$ gets closer to 0.

When the advantage is negative, the student already assigns a higher probability to the sampled token than JustRL-1.5B does.
Flipping the sign pushes this probability even higher.
As shown in \tabref{tab:reverse-saturation}, across critical positions, the mean student probability rises from 0.67 at step 25 to 0.96 at step 75.
Although the mean $\vert{}A_t^R\vert{}$ stays high, the higher probability lowers $w_t$.
As a result, the share of total $w_t$ at critical positions drops from 13.00\% to 3.26\%. 
Because these positions contribute less to the gradient, their effect weakens, which may help explain the partial recovery in accuracy.

\begin{table}[!h]
    \centering
    \caption{Student accuracy and statistics at critical positions during the flip probe.
    The last column reports the share of total \(w_t\) at critical positions, computed over tokens with nonzero updates.}
    \label{tab:reverse-saturation}
    \small
    \setlength{\tabcolsep}{7pt}
    \renewcommand{\arraystretch}{1.05}
    \begin{tabular}{rcccc}
        \toprule
        & & \multicolumn{3}{c}{\textbf{Critical positions}} \\
        \cmidrule(lr){3-5}
        \textbf{Step} & \textbf{Macro Avg@16 (\%)} & \textbf{Mean $|A_t^R|$} & \textbf{Mean $\pi_\theta$} & \textbf{Share of total $w_t$ (\%)} \\
        \midrule
        1   & --    & 0.96 & 0.22 & 43.90 \\
        \rowcolor{black!6}
        25  & 3.82  & 7.74 & 0.67 & 13.00 \\
        \rowcolor{black!6}
        75  & 33.04 & 7.98 & 0.96 & 3.26 \\
        100 & 34.67 & 6.62 & 0.98 & 1.50 \\
        150 & 41.48 & 6.91 & 0.99 & 1.11 \\
        175 & 45.12 & 5.67 & 0.97 & 2.59 \\
        \bottomrule
    \end{tabular}
\end{table}

\subsection{Position Selection by Student Uncertainty}
\label{app:localization-controls}

We can identify critical positions using the reference teacher's advantage magnitudes. 
Can they be identified from the student's predictions alone? 
We consider two measures of student uncertainty. 
We select positions where the student assigns low probability to the sampled token or where its next-token distribution has high entropy.

\begin{figure}[!h]
    \centering
    \includegraphics[width=\linewidth]{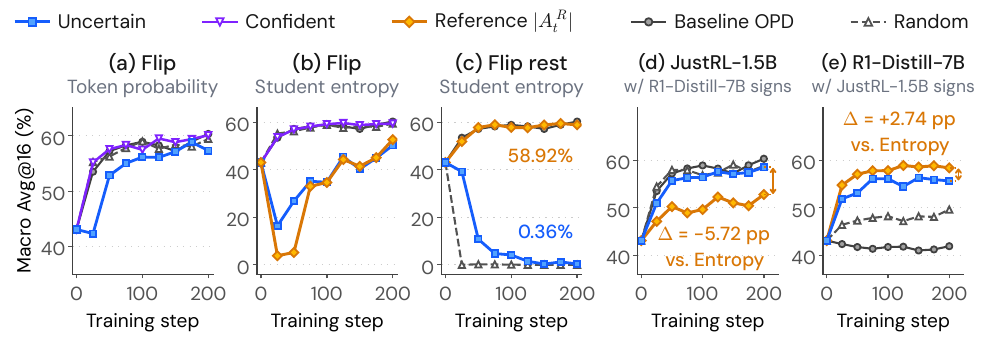}
    \caption{
        Sign probes with 20\% of positions selected.
        We flip JustRL-1.5B's signs at the selected positions (a--b) or the remaining positions (c).
        In (d--e), we replace the selected signs with those of the other teacher.
        Blue shows selection by the lowest sampled-token probability in (a) or the highest student entropy in (b--e).
    }
    \label{fig:uncertainty-controls}
\end{figure}

\paragraph{Flipping signs at uncertain positions}
In \figref[a--b]{fig:uncertainty-controls}, we find that high student entropy is a stronger indicator of sensitivity to sign flips than low sampled-token probability.
At step 200, flipping JustRL-1.5B's signs at the most uncertain 20\% of positions lowers Macro Avg@16 by 10.03 pp under entropy selection and 3.00 pp under probability selection. For comparison, flipping signs at critical positions lowers it by 7.60 pp.

\paragraph{Preserving signs at high-entropy positions}
Despite this sensitivity, \figref[c]{fig:uncertainty-controls} shows that preserving the signs at high-entropy positions alone does not sustain learning.
When we keep JustRL-1.5B's signs at the selected 20\% of positions and flip the rest, the student scores 0.36\% with entropy selection and 58.92\% with selection by reference advantage magnitude.

\paragraph{Replacing signs at high-entropy positions}
We next examine whether student entropy can identify positions where sign mismatches between teachers matter most for OPD.
\figref[d-e]{fig:uncertainty-controls} shows that replacing signs has a larger effect on student performance at critical positions (selected by the largest advantage magnitudes) than at high-entropy positions.
This phenomenon holds in both directions at all eight evaluations.
At step 200, when we replace JustRL-1.5B's signs with R1-Distill-7B's, the student scores 5.72 pp lower with magnitude selection than with entropy selection. In the reverse direction, the student scores 2.74 pp higher with magnitude selection.

\subsection{Gradient Analysis of the Flip Rest Probe}
\label{app:flip-rest-gradients}

Why does the Flip rest probe preserve OPD performance with magnitude selection but fail with entropy selection?

\begin{table}[!htb]
    \centering
    \caption{\textbf{Gradient analysis of the Flip rest probe.} Bold indicates which group has the larger aggregate gradient norm. Cosine similarity with standard OPD is measured before and after AdamW scaling. All gradients are measured at initialization.}
    \label{tab:protect-gradient-coherence}
    \small
    \setlength{\tabcolsep}{2.65pt}
    \renewcommand{\arraystretch}{1.13}
    \begin{tabular}{lccccccc}
    \toprule
    & \textbf{Token norms} & \multicolumn{2}{c}{\textbf{Group norm share (\%)}} & \multicolumn{2}{c}{\textbf{Cosine with OPD}} & \textbf{Flip rest} & \textbf{Sign} \\
    \cmidrule(lr){3-4}\cmidrule(lr){5-6}
    \textbf{Selection (20\%)} & \textbf{Share (\%)} & \textbf{Selected} & \textbf{Remaining} & \textbf{Before} & \textbf{After} & \textbf{Avg@16 (\%)} & \textbf{Mismatch (\%)} \\
    \midrule
    \rowcolor{black!6}
    Reference $|A_t^R|$ & 43.54 & \textbf{55.83} & 44.17 & +0.433 & +0.531 & 58.92 & 8.76 \\
    \rowcolor{black!6}
    Student entropy & 43.36 & 46.21 & \textbf{53.79} & \textminus{}0.186 & \textminus{}0.158 & 0.36 & 9.16 \\
    Lowest $\pi_\theta$ & 51.71 & 43.68 & \textbf{56.32} & \textminus{}0.386 & +0.146 & 47.99 & 9.23 \\
    Probed $|A_t^T|$ & 43.70 & 31.65 & \textbf{68.35} & \textminus{}0.893 & \textminus{}0.135 & -- & 8.77 \\
    Random & 20.02 & 20.19 & \textbf{79.81} & \textminus{}0.999 & \textminus{}0.813 & 0.00 & 9.00 \\
    \bottomrule
    \end{tabular}
\end{table}

\paragraph{Gradients of individual tokens}
Magnitude and entropy selection account for nearly the same share of the summed token-level gradient norms (\tabref{tab:protect-gradient-coherence}).
On the same batch of math rollouts at initialization, we compute the gradient of each sampled token's log probability with respect to the student's logits.
We sum the norms of these gradients and find that the selected 20\% of positions account for 43.54\% of the total with magnitude selection and 43.36\% with entropy selection.

\paragraph{Gradients of the selected and remaining positions}
At initialization, the cosine similarity between the Flip rest and standard OPD gradients is positive with magnitude selection (\(+0.433\)) and negative with entropy selection (\(-0.186\)).

Why does the cosine change sign? 
Individual gradient norms do not tell us whether gradients reinforce or cancel one another.
Instead, on the same batch, we sum the OPD parameter gradients separately over the selected 20\% of positions ($G_{\mathrm{keep}}$) and the remaining 80\% ($G_{\mathrm{flip}}$).
Standard OPD uses their sum ($G_{\mathrm{full}} = G_{\mathrm{keep}} + G_{\mathrm{flip}}$), while Flip rest uses their difference ($G_{\mathrm{rest}} = G_{\mathrm{keep}} - G_{\mathrm{flip}}$). Their inner product is
$$\langle G_{\mathrm{full}}, G_{\mathrm{rest}} \rangle = \Vert{}G_{\mathrm{keep}}\Vert{}_2^2 - \Vert{}G_{\mathrm{flip}}\Vert{}_2^2.$$
The cosine is therefore positive when the selected positions have the larger aggregate gradient norm and negative when the remaining positions do. 
The selected 20\% account for 55.83\% of the sum of the two norms with magnitude selection and 46.21\% with entropy selection.

\paragraph{Gradient alignment after AdamW scaling}
After AdamW scaling, the cosine similarity between the Flip rest and standard OPD gradients remains positive with magnitude selection (\(+0.531\)) and negative with entropy selection (\(-0.158\)).
AdamW scales each coordinate separately, which can change the direction of a gradient. To check whether this changes the sign of the cosine at initialization, we divide each coordinate of both gradients by its absolute value plus \(10^{-8}\) and recompute the cosine similarity. Of the five selection methods, only magnitude selection with \(|A_t^R|\) yields a positive cosine both before and after scaling on this batch.

\FloatBarrier
\subsection{Position Selection by Advantage Magnitude}
\label{app:selector-magnitude}

\begin{figure}[!h]
    \centering
    \includegraphics[width=\linewidth]{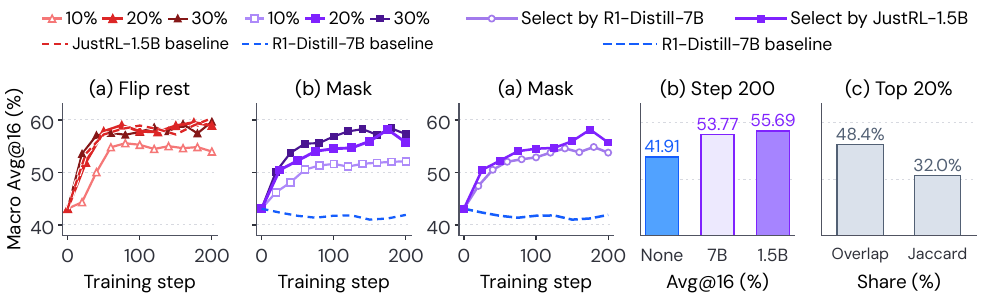}
    \par
    \begin{minipage}[t]{0.423\linewidth}
    \caption{
        Both the flip rest and mask probes achieve most of their gains by the default ratio $\rho = 20\%$.
    }
    \label{fig:ratio-sensitivity}
    \end{minipage}\hfill
    \begin{minipage}[t]{0.548\linewidth}
    \caption{
        Selecting positions by the probed teacher's own advantage magnitudes.
        (a--b)~Training curves and final score.
        (c)~Overlap of the selected positions.
    }
    \label{fig:selector-magnitude}
    \end{minipage}
\end{figure}

\paragraph{Effect of the selection ratio $\rho$}
In \figref{fig:ratio-sensitivity}, we find that both Flip rest and Mask achieve most of their gains by $\rho=20\%$.
For Flip rest, the scores at $\rho=20\%$ and $30\%$ stay close to standard OPD with JustRL-1.5B from early in training.
For Mask, all three selection ratios improve upon standard OPD with R1-Distill-7B, with a modest additional gain when increasing \(\rho\) from 20\% to 30\%.

\paragraph{Selecting positions with R1-Distill-7B}
\figref[a-b]{fig:selector-magnitude} shows that selecting positions by R1-Distill-7B’s own advantage magnitudes retains most of the masking gain.
We use JustRL-1.5B to identify sign mismatches. 
The student scores 53.77\%, compared with 55.69\% when JustRL-1.5B also selects the positions.
As \figref[c]{fig:selector-magnitude} shows, despite the similar gains, the two teachers select substantially different positions.
On the first shared batch, R1-Distill-7B’s top 20\% includes only 48.4\% of the positions in JustRL-1.5B's top 20\%.
With R1-Distill-7B selecting the positions, identifying sign mismatches remains important.
Masking all updates within its top 20\% yields 41.53\%, close to standard OPD (41.91\%). 
Masking only mismatched signs within the same set raises the score to 53.77\%.

\section{Sign Mismatches at Critical Positions}
\label{app:mismatch-probes}

\subsection{Replacing and Masking Mismatched Signs}
\label{app:spatial-concentration}

\begin{figure}[!ht]
\begin{minipage}[t]{.485\linewidth}
\vspace{0pt}
\includegraphics[width=\linewidth]{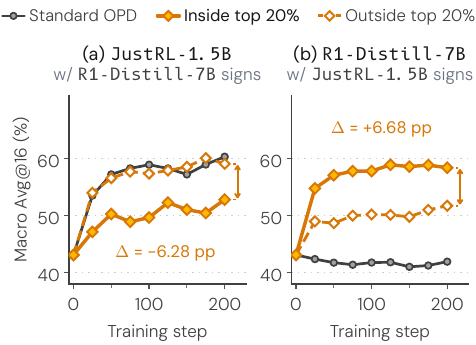}
\caption{OPD training dynamics. For both teachers, replacing advantage signs at critical positions affects OPD performance more than replacing them at the remaining positions.}
    \label{fig:inside-outside-sign-exchange}
\end{minipage}\hfill
\begin{minipage}[t]{.49\linewidth}
\vspace{0pt}
\captionsetup{type=table}
\caption{Math scores (\%) for masking within the critical set. 
We also report earlier Macro~Avg@16 scores and the benchmark breakdown.}
    \label{tab:within-set-zeroing}
    \fontsize{8.7}{10.75}\selectfont
\setlength{\tabcolsep}{0pt}
\begin{tabular*}{\linewidth}{@{\extracolsep{\fill}}lccc@{}}
\toprule
\textbf{Masked signs} & \textbf{Mismatched} & \textbf{Random} & \textbf{Matched} \\
\midrule
\multicolumn{4}{@{}l}{\textbf{Macro Avg@16} after OPD} \\
Seed 42 & \textbf{50.38} & 40.49 & 31.61 \\
Seed 43 & \textbf{50.43} & 41.04 & 32.47 \\
Seed 44 & \textbf{51.72} & 40.49 & 32.90 \\
Mean $\pm$ std & \textbf{50.84} $\pm$ 0.76 & 40.67 $\pm$ 0.32 & 32.33 $\pm$ 0.65 \\
\midrule
\multicolumn{4}{@{}l}{\textbf{Earlier Macro Avg@16} (seed 42)} \\
Step 25 & 47.2 & 41.5 & 35.5 \\
Step 100 & 49.7 & 42.0 & 33.1 \\
\midrule
\multicolumn{4}{@{}l}{\textbf{By benchmark} (seed 42, after OPD)} \\
AIME24 & 41.7 & 29.8 & 20.0 \\
AIME25 & 29.2 & 21.7 & 16.9 \\
AMC23 & 80.3 & 70.0 & 58.0 \\
\bottomrule
\end{tabular*}
\end{minipage}
\end{figure}

\paragraph{Replacing signs inside and outside the critical set}
\figref{fig:inside-outside-sign-exchange} shows that replacing signs at the critical 20\% of positions has a larger effect on the student's score than replacing signs at the remaining 80\%.
After 200 steps, replacing JustRL-1.5B's signs with R1-Distill-7B's lowers Macro Avg@16 relative to standard OPD by 7.53 pp inside the critical set and 1.25 pp outside it. Conversely, replacing R1-Distill-7B's signs with JustRL-1.5B's raises Macro Avg@16 by 16.49 pp for replacement inside the set and 9.81 pp for replacement outside it.

\paragraph{Masking matched and mismatched signs within the critical set}
\tabref{tab:within-set-zeroing} shows that with R1-Distill-7B, masking mismatched signs within the critical set improves Macro Avg@16 relative to random masking, while masking matched signs lowers it.
In each batch, we match the numbers of positive and negative updates masked across the three conditions, leaving some mismatches unmasked.
All three seeds show this phenomenon.

\paragraph{Masking rate during training}
On math, masking all sign mismatches at critical positions affects 8.77\% of valid tokens at the first step, close to the initial estimate of 8.75\%.
The masking rate rises to 14.78\% over the final 50 steps. Across all 200 steps, we mask 13.86\% of valid tokens.

\subsection{Sign Probes Across Domains and Model Families}
\label{app:cross-domain-probing}

\begin{figure}[H]
\begin{minipage}[t]{.56\linewidth}
\vspace{0pt}
\includegraphics[width=\linewidth]{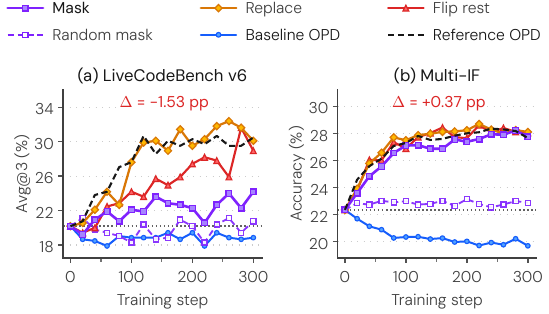}
\caption{
        Flip rest and mask probes generalize to code generation and instruction following.
        $\Delta$ is the final score difference (Flip rest $-$ Reference OPD). Dotted lines mark initial scores.
    }
    \label{fig:cross-domain-probing}
\end{minipage}\hfill
\begin{minipage}[t]{.415\linewidth}
\vspace{0pt}
\captionsetup{type=table}
\caption{Sign probe results (\%) across domains. Math is the macro-average over AIME24, AIME25, and AMC23.}
\label{tab:cross-domain-probing}
\fontsize{8.6}{10.28}\selectfont
\setlength{\tabcolsep}{0pt}
\begin{tabular*}{\linewidth}{@{\extracolsep{\fill}}lccc@{}}
\toprule
 & Math & Code & IF \\
\midrule
Initial student & 43.09 & 20.19 & 22.35 \\
\midrule
\multicolumn{4}{@{}l}{\emph{Probed teacher}}\\
Baseline & 41.91 & 18.86 & 19.70 \\
Random mask & 41.53 & 20.76 & 22.88 \\
Mask & 55.69 & 24.19 & 27.75 \\
Replace & 58.40 & 30.10 & 28.10 \\
Recovery & 83.6\% & 47.4\% & 95.8\% \\
\midrule
\multicolumn{4}{@{}l}{\emph{Reference teacher}}\\
Reference OPD & 60.33 & 30.48 & 27.66 \\
Flip rest & 58.92 & 28.95 & 28.03 \\
\bottomrule
\end{tabular*}
\par\smallskip
Recovery is the gain from Mask divided by the gain from Replace, both relative to Baseline.
\end{minipage}
\end{figure}

The finding of sign probes on math can extend to code generation and instruction following.

\paragraph{Flipping signs outside critical positions across domains}
On code generation and instruction following, as \figref{fig:cross-domain-probing} shows, the student retains most of the gains from standard OPD when we flip the effective teacher's advantage signs outside critical positions.
We train R1-Distill-1.5B with sampled-token OPD.
\tabref{tab:cross-domain-probing} reports the final scores.
On LiveCodeBench v6 with Nemotron-1.5B, the student gains 10.29 pp over its initial score under standard OPD and 8.76 pp with Flip rest. On Multi-IF with UltraData-IF-1.5B, the corresponding gains are 5.31 and 5.68 pp.

\paragraph{Masking mismatched signs across domains}
\figref{fig:cross-domain-probing} suggests masking sign mismatches at critical positions improves OPD with R1-Distill-7B on these domains.
Compared with standard OPD, masking improves the score by 5.33 pp on LiveCodeBench v6 and 8.05 pp on Multi-IF (\tabref{tab:cross-domain-probing}).
Masking recovers substantial gains from sign replacement on both domains.

\paragraph{Masking on OLMo-2}
\label{app:olmo-mask}
On Multi-IF, masking sign mismatches also outperforms random masking when we switch both the student and the teachers to the OLMo-2 family.
We train OLMo-2-1B-SFT with OLMo-2-7B-Instruct as the teacher and mask updates at critical positions where its advantage sign differs from that of OLMo-2-1B-Instruct. The student scores higher than with random masking on all three turns, reaching 24.43\% on the third turn compared with 22.20\% under random masking. Across training, the two methods mask 9.36\% and 7.83\% of valid tokens, respectively.

\begingroup
\setlength{\intextsep}{6pt}
\par\smallskip\noindent
\begin{minipage}[c]{.342\linewidth}
\centering
\includegraphics[width=0.95\linewidth,trim=0 0 202.34 0,clip]{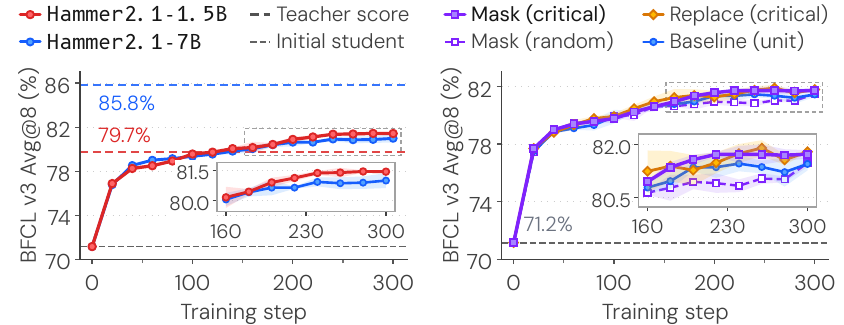}
\par\captionsetup{justification=raggedright}\captionof{figure}{Standard OPD. Lines show three-seed means. Shading shows $\pm$1 standard deviation.}\label{fig:tool-multiseed}
\end{minipage}\hfill
\begin{minipage}[c]{.634\linewidth}
\centering
\par\captionof{table}{Student scores on BFCL v3 (Avg@8, \%). Counts show how many seeds improved over steps~200--300.}\label{tab:tool-multiseed}
\footnotesize
\setlength{\tabcolsep}{1pt}
\begin{tabular*}{\linewidth}{@{\extracolsep{\fill}}lccccc@{}}
\toprule
& \multicolumn{4}{c}{Steps 200--300} & Step 300 \\
\cmidrule(lr){2-5}\cmidrule(l){6-6}
Teacher & Seed 42 & Seed 43 & Seed 44 & Mean & Mean \\
\midrule
Hammer2.1-7B & 80.87 & 80.96 & 80.63 & 80.82 & 80.99 \\
Hammer2.1-1.5B & 81.17 & 81.31 & 81.34 & 81.27 & 81.43 \\
\midrule\multicolumn{6}{@{}l}{\emph{Gain from using Hammer2.1-1.5B (percentage points)}} \\
Over Hammer2.1-7B (3/3) & $+0.30$ & $+0.35$ & $+0.71$ & $+0.45$ & $+0.44$ \\
\bottomrule
\end{tabular*}
\end{minipage}\par
\paragraph{BFCL v3 Results Across Three Seeds}
\label{app:tool-multiseed}
Across all three seeds, we find that both teachers improve the student, but the student learns less from the stronger teacher (\figref{fig:tool-multiseed}, \tabref{tab:tool-multiseed}).

\par\smallskip\noindent
\begin{minipage}[c]{.342\linewidth}
\centering
\includegraphics[width=0.95\linewidth,trim=202.34 0 0 0,clip]{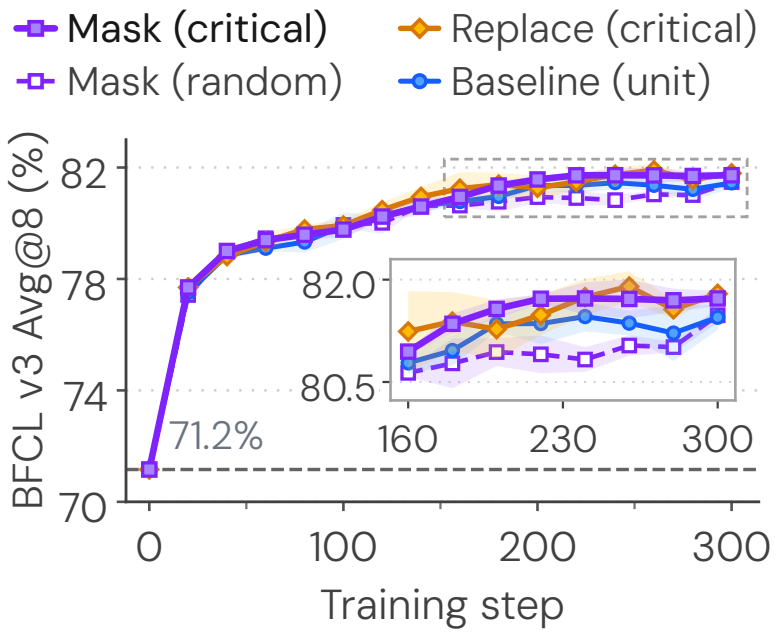}
\par\captionsetup{justification=raggedright}\captionof{figure}{Sign probing. Lines show three-seed means. Shading shows $\pm$1 standard deviation.}\label{fig:tool-multiseed-probes}
\end{minipage}\hfill
\begin{minipage}[c]{.634\linewidth}
\centering
\par\captionof{table}{BFCL v3 scores with Hammer2.1-7B (Avg@8, \%). We mask or replace mismatched signs at critical positions.}\label{tab:tool-multiseed-probes}
\footnotesize
\setlength{\tabcolsep}{1pt}
\begin{tabular*}{\linewidth}{@{\extracolsep{\fill}}lccccc@{}}
\toprule
& \multicolumn{4}{c}{Steps 200--300} & Step 300 \\
\cmidrule(lr){2-5}\cmidrule(l){6-6}
Training condition & Seed 42 & Seed 43 & Seed 44 & Mean & Mean \\
\midrule
No masking & 81.59 & 81.35 & 81.16 & 81.37 & 81.45 \\
Random masking & 80.97 & 81.05 & 81.09 & 81.03 & 81.48 \\
Mask sign mismatches & 81.55 & 81.82 & 81.71 & 81.69 & 81.72 \\
Replace mismatched signs & 81.38 & 81.78 & 81.72 & 81.63 & 81.79 \\
\midrule\multicolumn{6}{@{}l}{\emph{Gain from masking sign mismatches (percentage points)}} \\
Over random masking (3/3) & $+0.58$ & $+0.77$ & $+0.62$ & $+0.66$ & $+0.25$ \\
Over no masking (2/3) & $-0.04$ & $+0.47$ & $+0.55$ & $+0.33$ & $+0.27$ \\
\bottomrule
\end{tabular*}
\end{minipage}

\paragraph{Does masking help across seeds?}
\figref{fig:tool-multiseed-probes} shows the training dynamics and \tabref{tab:tool-multiseed-probes} reports the scores.
We find that masking sign mismatches at critical positions outperforms random masking for all three seeds and no masking for two of the three seeds.

\subsection{Does Resampling at Critical Positions Improve Answer Accuracy?}
\label{app:token-resampling}

One possibility is that tokens sampled at critical positions with mismatched signs are more likely to lead to incorrect answers. 
To test this possibility, we freeze the initial student and compare two ways of continuing from the same prefix \(h_t\).
We either keep the original token \(y_t\) or resample it from \(\pi_\theta(\cdot\mid h_t)\), then let the student finish the response. Across 512 math problems (32,768 continuations), resampling changes answer accuracy by less than 1 pp on average at positions with mismatched signs. The average difference is also below 1 pp at critical positions with matched signs.
At positions with mismatched signs, changes in answer accuracy are not significantly associated with JustRL-1.5B's advantage sign.

\subsection{Can Reduced Gradient Conflict Explain the Gains?}
\label{app:gradient-alignment}

At critical positions where the two teachers assign opposite signs, replacing the sign reverses the token's gradient contribution, while masking the update removes it.
Do these gradients align more closely when the student's score improves?
Each OPD update combines gradients from several micro-batches and we measure alignment across these micro-batches. 
We report the mean pairwise cosine similarity and the conflict rate, defined as the fraction of pairs with negative cosine similarity. 
Better alignment corresponds to a higher mean cosine and a lower conflict rate.

\begin{minipage}[t]{.661\linewidth}
\vspace{0pt}\includegraphics[width=\linewidth]{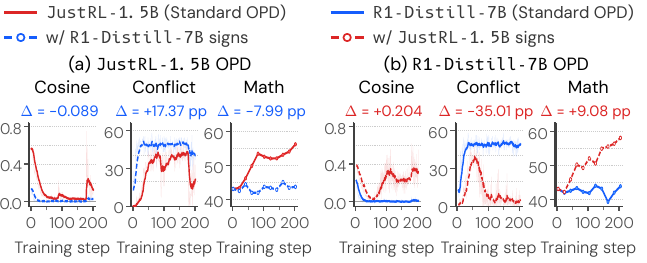}
\captionof{figure}{Gradient alignment and math scores for R1-Distill-1.5B under sign swaps.
        Each row keeps one teacher's advantage magnitudes fixed.
        $\Delta$ is the mean difference from standard OPD.
    }\label{fig:gradient-alignment-swap}
\end{minipage}\hfill
\begin{minipage}[t]{.325\linewidth}
\vspace{0pt}\includegraphics[width=\linewidth]{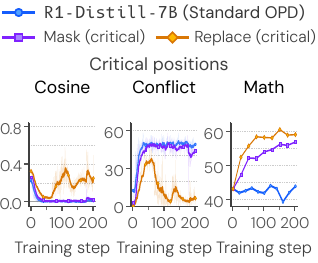}
\captionof{figure}{OPD training dynamics when we mask or replace mismatched signs.}
\label{fig:gradient-alignment-probing}
\end{minipage}

\paragraph{Gradient analysis across probes}
\figref{fig:gradient-alignment-swap} shows that the student scores higher when gradients align more closely, appearing to support this hypothesis.
With R1-Distill-7B's signs, the mean cosine is near zero and about half the gradient pairs conflict. Replacing R1-Distill-7B's signs with JustRL-1.5B's raises the mean cosine and lowers the conflict rate. Replacing JustRL-1.5B's signs with R1-Distill-7B's has the opposite effect.
However, in \figref{fig:gradient-alignment-probing}, we find that this assumption does not always hold.
Mask improves the student's score with little change in mean cosine or conflict rate relative to standard OPD, with R1-Distill-7B.

\paragraph{Details of the metrics}
Let $G_i$ denote the gradient of micro-batch \(i\) before clipping and \(\mathcal P\) the set of pairs \((i,j)\) with \(i<j\) and both gradients nonzero. 
We compute the two metrics~\citep{yu2020gradientsurgery} as:
\begin{equation}
\mathrm{Sim} = \frac{1}{|\mathcal{P}|}\sum_{(i,j)\in\mathcal{P}} \frac{G_i^\top G_j}{\|G_i\|_2\|G_j\|_2},
\qquad
\mathrm{Conflict} = \frac{1}{|\mathcal{P}|}\sum_{(i,j)\in\mathcal{P}} \mathbb{I}\!\left[G_i^\top G_j < 0\right],
\label{eq:gradient-metrics}
\end{equation}
where $\mathbb{I}[\cdot]$ is the indicator function.
We sample 4,096 parameter coordinates per FSDP rank (32,768 in total) with offsets fixed by seed 42. 
We compute the metrics in FP32 and aggregate them in FP64, weighting each rank by its size.

\subsection{Alignment with RL Parameter Updates}
\label{app:param-alignment}

We use JustRL-1.5B to select critical positions and identify where its advantage signs differ from those of R1-Distill-7B. To measure alignment independently of the model used to identify these positions, we use a second RL model, DeepScaleR-1.5B-Preview. We denote the parameter change from the initial student (R1-Distill-1.5B) to DeepScaleR-1.5B-Preview by \(\Delta W_{\mathrm{RL}}\).

\paragraph{Initial gradient projections}
In \figref[a]{fig:param-alignment}, we measure how strongly the mean OPD gradient at initialization points along or against the RL direction. We divide positions into four groups according to whether they are critical and whether the two teachers agree on the advantage sign. To control for differences in the proportion of positive and negative updates, we sample 103,999 positions without replacement from each group, matching the counts of positive and negative updates across groups.

To control for differences in advantage magnitude, we retain only the sign of each advantage from R1-Distill-7B and set its magnitude to one. For each group \(\mathcal B\), we compute the mean gradient \(G_{\mathcal B}\) and its signed projection onto the RL direction. Both vectors include all trainable parameters.
\begin{equation}
    G_{\mathcal B} = \frac{1}{|\mathcal B|}\sum_{t\in\mathcal B}
    \operatorname{sign}(A_t^T)\,\nabla_\theta\log\pi_\theta(y_t\mid h_t),
    \qquad
    \mathrm{Projection} = \frac{\langle G_{\mathcal B},\Delta W_{\mathrm{RL}}\rangle}{\|\Delta W_{\mathrm{RL}}\|_2}.
\end{equation}
We repeat the sampling three times on the same batch of math rollouts at initialization.
Each bar in \figref[a]{fig:param-alignment} shows the mean of the three signed projections.

{\setlength{\columnsep}{12pt}\setlength{\intextsep}{0pt}\begin{wraptable}[10]{r}{0.48\linewidth}
\centering
\caption{OPD runs in \figref[c]{fig:param-alignment}.}
\label{tab:alignment-run-types}
\footnotesize
\begin{tabular*}{\linewidth}{@{\extracolsep{\fill}}lr@{}}
\toprule
\textbf{Setting} & \textbf{Runs}\\
\midrule
Standard OPD & 2\\
Fixed advantage magnitude & 3\\
Masking & 6\\
Sign replacement or flipping & 7\\
Updates at only 20\% of positions & 3\\
Other runs with JustRL-1.5B & 4\\
\midrule
\textbf{Total} & \textbf{25}\\
\bottomrule
\end{tabular*}
\end{wraptable}
\paragraph{Alignment after OPD}
After training, we ask how closely the direction of the student's cumulative parameter update matches the RL direction.
We define \(\Delta W_{\mathrm{OPD}}\) as the student's parameters after 200 OPD steps minus its initial parameters. 
We measure alignment by the cosine similarity between \(\Delta W_{\mathrm{OPD}}\) and \(\Delta W_{\mathrm{RL}}\), restricting both vectors to the Transformer layers and excluding the token embeddings and output head.
We use this measure to compare masking strategies in \figref[b]{fig:param-alignment} and to examine how alignment relates to Macro Avg@16 across runs in \figref[c]{fig:param-alignment}.
Each point in \figref[c]{fig:param-alignment} represents one of 25 non-collapsed math OPD runs evaluated after OPD.
We list these runs in \tabref{tab:alignment-run-types}.

For the experiments in \figref{fig:ratio-sensitivity}, we use only the runs that select 20\% of positions.
For those in \figref{fig:cheap-rl-reference}, we use only the 400-step RL checkpoint as the reference for masking.
\par}

{\setlength{\columnsep}{12pt}\setlength{\intextsep}{0pt}\begin{wraptable}[9]{r}{0.7\linewidth}
\centering
\caption{Correlation between alignment and OPD performance (Pearson's $r$ and Spearman's $\rho$).}
\label{tab:rl-alignment-corr}
\footnotesize
\setlength{\tabcolsep}{0pt}
\renewcommand{\arraystretch}{1}
\begin{tabular*}{\linewidth}{@{\extracolsep{\fill}}lcccc@{}}
\toprule
& \multicolumn{2}{c}{\textbf{25 runs}} & \multicolumn{2}{c}{\textbf{28 runs}} \\
\cmidrule(lr){2-3}\cmidrule(lr){4-5}
\textbf{RL reference} & $r$ & $\rho$ & $r$ & $\rho$ \\
\midrule
DeepScaleR-1.5B & 0.979 & 0.935 & 0.892 & 0.947 \\
ProRL-1.5B~\citep{liu2025prorl} & 0.986 & 0.929 & 0.802 & 0.924 \\
JustRL-1.5B & 0.955 & 0.930 & 0.708 & 0.924 \\
\bottomrule
\end{tabular*}
\end{wraptable}
\paragraph{Robustness of the correlation}
In \tabref{tab:rl-alignment-corr}, we 
show  that alignment strongly correlates with OPD performance across all three RL references.
We first check whether a few runs drive the correlation in \figref[c]{fig:param-alignment}.
With DeepScaleR, Pearson's \(r\) ranges from 0.976 to 0.983 when we remove one run at a time and remains at 0.975 when we remove all three masking runs in \figref[b]{fig:param-alignment}.
We also check whether restricting our analysis to non-collapsed runs affects this finding.
Including three additional collapsed runs lowers Pearson's \(r\), but Spearman's \(\rho\) remains above 0.92 for all three references.
\par}

%% file: sections/appendix/D_mechanisms_details.tex
\section{Addressing Sign Mismatches Without a Reference Teacher}
\label{app:mechanisms}

\subsection{Prediction Overlap and Prefix Continuation}
\label{app:teacher-sign-cases}

\begin{table}[!h]
\centering
\caption{Teachers often assign opposite advantage signs to the same top-ranked token.}
\label{tab:top1-sign-agreement-summary}
\small
\renewcommand{\arraystretch}{1}
\begin{tabular*}{\linewidth}{@{\extracolsep{\fill}}lcccc@{}}
\toprule
\multirow{4}{*}{\textbf{Domain}} & \multirow{4}{*}{\textbf{Prefixes}} & \multicolumn{2}{c}{\multirow{2}{*}{\textbf{All Prefixes}}} & \textbf{Prefixes with the} \\
 & & & & \textbf{Same Top-1 Token} \\
\cmidrule(lr){3-4}\cmidrule(l){5-5}
 & & \textbf{Same Top-1} & \textbf{Same Top-1 Token,} & \multirow{2}{*}{\textbf{Opposite Signs (\%)}} \\
 & & \textbf{Token (\%)} & \textbf{Opposite Signs (\%)} & \\
\midrule
Math (All Positions)            & 106.9M & $\ge$ 80.77 & $\ge$ 35.53 & 43.99 \scriptsize{(42.33--44.68)} \\
Math (Critical Positions)       & 21.4M  & $\ge$ 49.28 & $\ge$ 18.55 & 37.64 \scriptsize{(32.05--40.68)} \\
\midrule
Code                  & 3.57M  & 70.65 & 31.53 & 44.63 \\
Instruction following & 431.5K & 66.11 & 31.91 & 48.26 \\
Tool use              & 9.0K   & 95.40 $\pm$ 0.08 & 18.92 $\pm$ 1.44 & 19.83 $\pm$ 1.52 \\
\bottomrule
\end{tabular*}
\end{table}

\paragraph{Sign mismatches across domains}
\tabref{tab:top1-sign-agreement-summary} reports the detailed results.
When both teachers predict the same top-1 token, they assign it opposite advantage signs 44.63\% of the time on code, 48.26\% on instruction following.
The mismatch rate is lower on tool use (19.83\%), where both teachers improve the student.
At critical positions in math, this rate is 37.64\% among verified matching predictions.

\paragraph{Measuring sign mismatches on shared top-1 predictions}
We compute full-vocabulary probabilities using FP32 log-softmax at temperature 1.0. For the 17,388 math responses from R1-Distill-1.5B, we store each teacher's probabilities only for the student's top 16 tokens and the sampled token. We can verify a teacher's top prediction if the largest stored probability exceeds the total probability of all omitted tokens. Counting only verified matches gives lower bounds ($\ge$) on how often the teachers agree and how often they agree but assign opposite signs.
The ranges in parentheses in \tabref{tab:top1-sign-agreement-summary} show how unverified predictions could affect the mismatch rate among matches. 
In other domains, we store the full distributions.

\begin{figure}[!h]
    \centering
    \definecolor{caseborder}{HTML}{A5B1C0}
    \definecolor{caseink}{HTML}{263445}
    \setlength{\fboxsep}{4pt}
    \setlength{\fboxrule}{0.45pt}
    \newcommand{\casecolumn}[3]{\begin{minipage}[t]{#1\linewidth}\vspace{0pt}
        \color{caseink}\fontsize{8.2}{9.45}\selectfont
        \parindent=0pt\parskip=0pt\hyphenpenalty=9000\emergencystretch=1em
        {\fontsize{9.0}{10}\selectfont\bfseries #2\par}\smallskip
        #3\par
        \end{minipage}}
    \newcommand{\caseslice}[2]{\hbox{\includegraphics[width=\linewidth,viewport=344 #1 463 #2,clip]{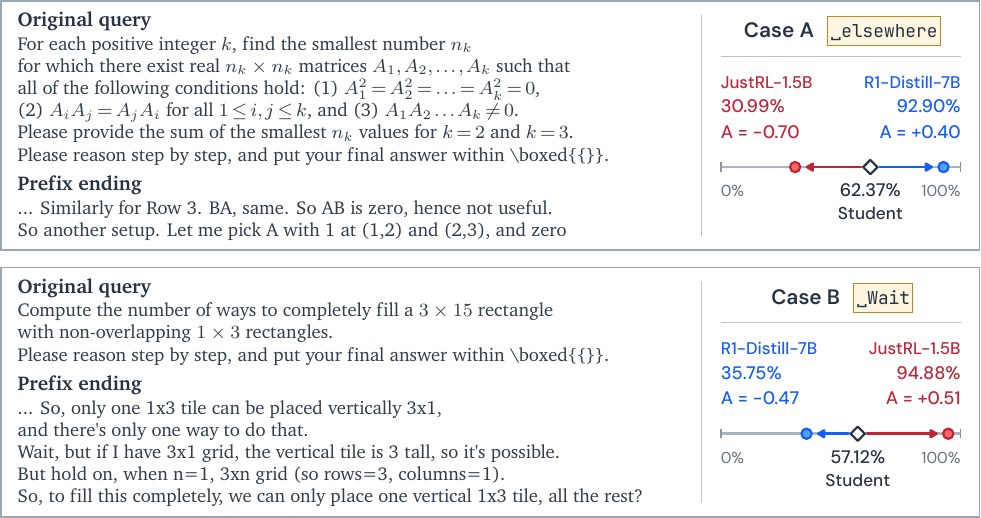}}}
    \newcommand{\caserow}[5]{\fcolorbox{caseborder}{white}{\begin{minipage}{\dimexpr\linewidth-2\fboxsep-2\fboxrule\relax}
        \noindent\hbox to \linewidth{\casecolumn{#1}{Original query}{#3}\hfil
        {\color{caseborder}\vrule width .35pt}\hfil
        \casecolumn{#2}{Prefix ending}{#4}\hfil
        {\color{caseborder}\vrule width .35pt}\hfil
        \begin{minipage}[t]{.225\linewidth}\vspace{0pt}
        \offinterlineskip #5
        \end{minipage}}\end{minipage}}}
    \caserow{.510}{.225}{For each positive integer $k$, find the smallest number $n_k$ for which there exist real $n_k\times n_k$ matrices $A_1,A_2,\ldots,A_k$ such that all of the following conditions hold:
        (1)~$A_1^2=A_2^2=\cdots=A_k^2=0$,
        (2)~$A_i A_j=A_j A_i$ for all $1\le i,j\le k$, and
        (3)~$A_1 A_2\cdots A_k\ne 0$.
        Please provide the sum of the smallest $n_k$ values for $k=2$ and $k=3$.
        Please reason step by step, and put your final~answer~within~\textbackslash boxed\{\{\}\}.}{\ldots{} Similarly for Row 3. $BA$, same. So $AB$ is zero, hence not useful. So another setup. Let me pick $A$ with $1$ at $(1,2)$ and $(2,3)$, and zero}{\caseslice{225}{242}\caseslice{179}{216}\caseslice{139}{175}}\par
    \vspace{2pt}
    \caserow{.282}{.453}{Compute the number of ways to completely fill a $3\times 15$ rectangle with non-overlapping $1\times 3$ rectangles.
        Please reason step by step, and put your final answer within \textbackslash boxed\{\{\}\}.}{\ldots{} So, only one $1\times 3$ tile can be placed vertically $3\times 1$, and there's only one way to do that. Wait, but if I have $3\times 1$ grid, the vertical tile is $3$ tall, so it's possible. But hold on, when $n=1$, $3\times n$ grid (so $\mathrm{rows}=3$, $\mathrm{columns}=1$). So, to fill this completely, we can place only one vertical $1\times 3$ tile, all the rest?}{\caseslice{97}{114}\caseslice{51}{88}\caseslice{11}{47}}
    \caption{Both teachers rank ``elsewhere'' first in Case A and ``Wait'' first in Case B, yet they give each token opposite advantage signs. 
    ``\texttt{...}'' marks omitted text and ``\texttt{\textvisiblespace{}}'' a leading space.}
    \label{fig:teacher-sign-cases}
\end{figure}

\paragraph{Examples of opposite advantage signs}
\figref{fig:teacher-sign-cases}
shows two cases.
In Case A, JustRL-1.5B assigns a negative advantage to ``elsewhere'' and R1-Distill-7B assigns a positive one. In Case B, JustRL-1.5B assigns a positive advantage to ``Wait'' and R1-Distill-7B assigns a negative one.

\paragraph{Top-$K$ overlap}
We analyze 1,731,952 valid tokens sampled by the initial student across 256 math responses. The two teachers assign opposite advantage signs to 45.8\% of these tokens. Among the 95.6\% of tokens that appear in both teachers' top 16 predictions, the mismatch rate is nearly identical (45.9\%). Masking tokens outside R1-Distill-7B's top 16 would retain this entire subset, which accounts for about 95.8\% of all sign mismatches.

\begin{table}[!h]
\centering
\caption{Math Avg@16 (\%) before and after OPD with R1-Distill-7B. Teachers complete responses after the first 25\%. }
\label{tab:primary-math-proxies}
\small
\renewcommand{\arraystretch}{1.08}
\begin{tabular*}{\linewidth}{@{\extracolsep{\fill}}lcccccc@{}}
\toprule
\textbf{Completed by} & \textbf{OPD Step} & \textbf{AIME24} & \textbf{AIME25} & \textbf{AMC23} & \textbf{Macro} & \textbf{Macro Change (pp)} \\
\midrule
\multirow{2}{*}{Student} & 0 & 33.75 & 24.58 & 70.94 & 43.09 & \multirow{2}{*}{$-1.18$} \\
 & 200 & 33.54 & 22.50 & 69.69 & 41.91 &  \\
\midrule
\multirow{2}{*}{JustRL-1.5B} & 0 & 43.12 & 31.67 & 81.25 & 52.01 & \multirow{2}{*}{$-0.81$} \\
 & 200 & 40.83 & 29.17 & 83.59 & 51.20 &  \\
\midrule
\multirow{2}{*}{R1-Distill-7B} & 0 & 43.96 & 29.38 & 83.59 & 52.31 & \multirow{2}{*}{$\mathbf{+2.64}$} \\
 & 200 & 48.54 & 31.46 & 84.84 & 54.95 &  \\
\bottomrule
\end{tabular*}
\end{table}

\paragraph{Prefix continuation}
If a teacher becomes more accurate at completing the student's responses, does the student also become more accurate on its own?
In \tabref{tab:primary-math-proxies}, we give each teacher the first 25\% of each student response and ask it to finish the solution.
After 200 OPD steps with R1-Distill-7B, the student's score falls from 43.09\% to 41.91\%.
R1-Distill-7B's score on the continuation task rises from 52.31\% to 54.95\%. 
Its lead over JustRL-1.5B on this task widens from 0.30 to 3.75 pp.

\begin{minipage}{\linewidth}
    \captionsetup{type=figure}
    \centering
    \includegraphics[width=0.95\linewidth]{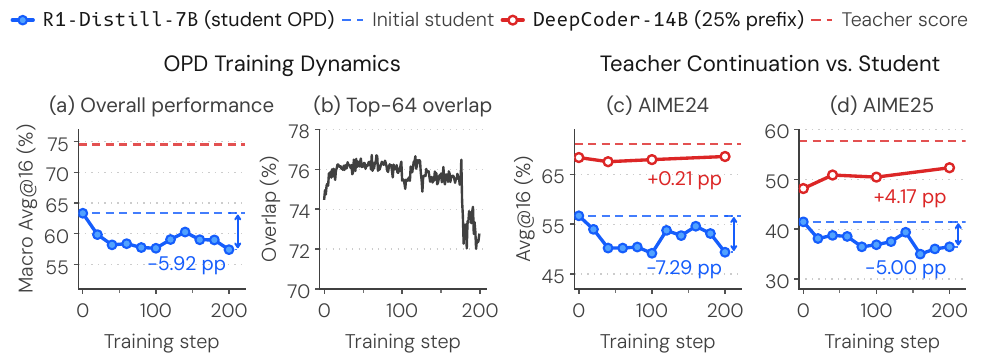}
    \caption{Top-64 OPD with R1-Distill-7B as the student and DeepCoder-14B as the teacher. 
    (a) Student Macro Avg@16. 
    (b) Top-64 overlap between the student and teacher. 
    (c--d) AIME accuracy of the student and the teacher continuing from the first 25\% of the student's response.}
    \label{fig:overlap-continuation-performance}
\end{minipage}

\paragraph{Additional evidence from DeepCoder-14B}
We track both prediction overlap and continuation accuracy as R1-Distill-7B learns from DeepCoder-14B~\citep{luo2025deepcoder}. 
We find that prediction overlap and teacher continuation accuracy can both increase while student performance declines.
Early in OPD, R1-Distill-7B's Macro Avg@16 falls as its top-64 predictions overlap more with the teacher's.
On both AIME benchmarks, DeepCoder-14B becomes more accurate at completing the student's responses while the student becomes less accurate on its own.

\subsection{Simple Filtering and Temperature Scaling}
\label{app:conflict-and-temp}

\paragraph{Do sign mismatches concentrate in one part of the response?}
We divide each of 32 math rollouts from the initial student into three equal parts (\figref[a]{fig:lexical-mismatches}).
The two teachers assign opposite signs at 44.93\% of critical positions in the first third, 43.63\% in the middle, and 42.85\% in the last.
Overall, they disagree at 24,197 of 55,285 critical positions (43.77\%), accounting for 8.75\% of all valid tokens.

\begin{figure}[!h]
    \centering
    \includegraphics[width=0.61\linewidth]{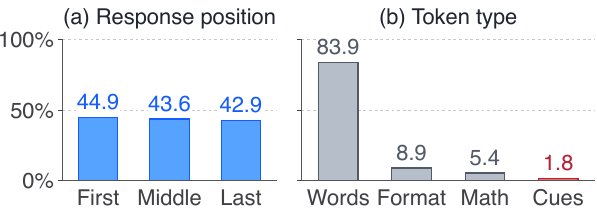}
    \captionsetup{skip=4pt,justification=raggedright}
    \caption{Sign mismatches at critical positions on 32 math rollouts from the initial student. (a) Fraction of critical positions where the two teachers assign opposite advantage signs in each third of a response. (b) Share of the 24,197 mismatches by token type.}
    \label{fig:lexical-mismatches}
\end{figure}

\paragraph{Which tokens receive opposite signs?}
Explicit transition cues such as “Wait” account for only 1.78\% of the mismatches at critical positions (\figref[b]{fig:lexical-mismatches}).
Most occur on ordinary content words (83.87\%).
Formatting tokens and math symbols account for 8.91\% and 5.43\%.

\begin{figure}[!h]
    \centering
    \includegraphics[width=\linewidth]{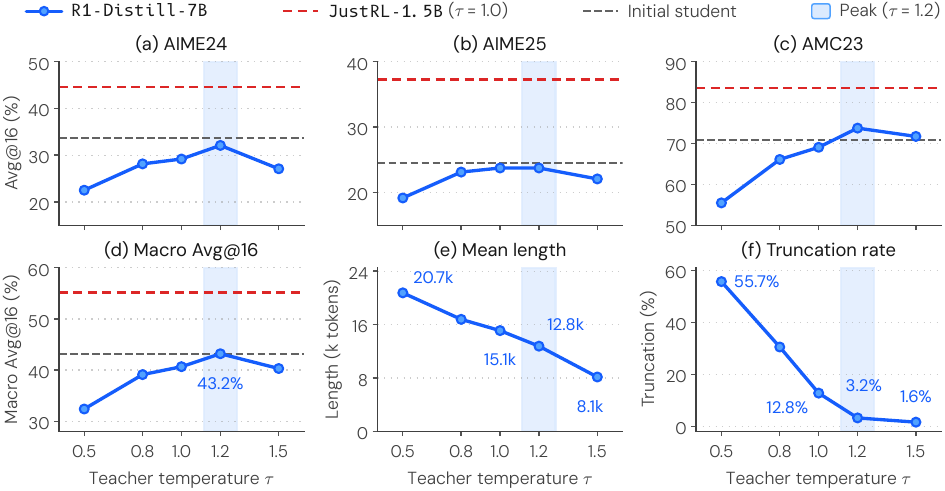}
    \caption{Teacher temperature scaling (R1-Distill-1.5B distilled from R1-Distill-7B).}
    \label{fig:teacher-temperature}
\end{figure}

\paragraph{Can temperature scaling restore OPD gains?}
No. 
\figref{fig:teacher-temperature} shows that adjusting R1-Distill-7B's temperature does not improve OPD gains, leaving student performance close to or below its initial level 
Because changing the teacher's temperature can directly alter advantage signs, we test whether temperature scaling can improve OPD without identifying sign mismatches.
Under Top-16 OPD, raising $\tau$ from 1.0 to 1.5 reduces the truncation rate from 12.8\% to 1.6\%, yet Macro Avg@16 peaks at 43.2\% ($\tau=1.2$), close to the initial student's 43.1\%, and drops to 40.3\% at $\tau=1.5$.
Below $\tau=1.0$, responses grow longer, truncation becomes more frequent, and student scores drop.

\subsection{Positive versus Negative Updates}
\label{app:positive-negative}

\begin{table}[!h]
\centering
\caption{Share of negative advantages ($A_t < 0$). Each domain lists the effective teacher first and the ineffective teacher second. Bold marks the larger increase at critical positions.}
\label{tab:cross-domain-negative-share}
\small
\setlength{\tabcolsep}{9pt}
\renewcommand{\arraystretch}{1.12}
\begin{tabular}{@{}llccc@{}}
\toprule
\textbf{Domain} & \textbf{Teacher} & \textbf{All Positions (\%)} & \textbf{Critical Positions (\%)} & \textbf{Increase (pp)} \\
\midrule
\multirow{2}{*}{Math} & JustRL-1.5B            & 52.75 & 69.86 & $\mathbf{+17.11}$ \\
                      & R1-Distill-7B          & 55.81 & 59.41 & $+3.60$  \\
\midrule
\multirow{2}{*}{Code} & Nemotron-1.5B          & 69.20 & 80.68 & $\mathbf{+11.48}$ \\
                      & R1-Distill-7B          & 56.25 & 60.11 & $+3.86$  \\
\midrule
\multirow{2}{*}{\makecell[l]{Instruction\\following}} & UltraData-IF-1.5B & 39.25 & 62.43 & $\mathbf{+23.18}$ \\
                      & R1-Distill-7B          & 63.29 & 67.94 & $+4.65$  \\
\bottomrule
\end{tabular}
\end{table}

\paragraph{Negative advantages at critical positions}
\tabref{tab:cross-domain-negative-share} reports the share of negative advantages across domains and shows that both teachers assign negative advantages more often at critical positions than overall.
In all three domains, the increase is larger for the effective teacher.
For example, on instruction following, the percentage rises by 23.18 percentage points for UltraData-IF-1.5B and by 4.65 points for R1-Distill-7B, yet remains lower for UltraData-IF-1.5B.

\begin{figure}[!h]
    \centering
    \includegraphics[width=\linewidth]{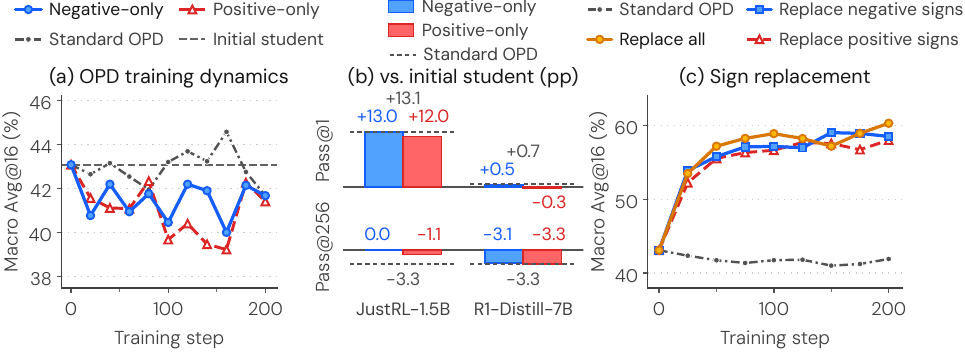}
    \caption{Training R1-Distill-1.5B.
(a--b) Positive-only and negative-only Top-16 OPD. (a) Macro Avg@16 with R1-Distill-7B. (b) Changes in Pass@\(k\) vs. the initial student after OPD with each teacher.
(c) Sampled-token OPD with unit magnitudes.}
    \label{fig:r1-7b-polarity}
\end{figure}

\paragraph{Does keeping only negative updates help?}
In \figref{fig:r1-7b-polarity}, keeping only negative updates helps with JustRL-1.5B but fails to recover OPD gains with R1-Distill-7B.
With JustRL-1.5B, negative-only Top-16 OPD improves Pass@1 and, unlike positive-only OPD, preserves Pass@256.
With R1-Distill-7B, both variants leave Macro Avg@16 below its initial value after 200 steps.

\paragraph{Does one direction of sign mismatch matter more?}
As \figref[c]{fig:r1-7b-polarity} shows, replacing mismatched signs in either direction yields similar gains.
We apply the Replace probe (\figref[a]{fig:probing-protocol}), replacing R1-Distill-7B’s signs with JustRL-1.5B’s in one direction at a time.
Relative to standard OPD, changing only positive signs to negative improves Macro Avg@16 by 16.1 pp after 200 steps. Changing only negative signs to positive improves it by 16.6 pp.

%% file: sections/appendix/E_early_rl_checkpoints.tex
\section{OPD with Early RL Checkpoints}
\label{app:early-rl-checkpoints}

\subsection{Further Experiments with Early RL Checkpoints}
\label{app:continued-rl}

\paragraph{Early RL checkpoints as teachers or masking references}
How well would the original student perform if we used the same checkpoints as teachers instead?
After 200 OPD steps, direct distillation and masking yield similar scores for the 200-, 400-, and 1,000-step checkpoints.
For example, with the 400-step checkpoint, the student scores 48.21\% with direct distillation and 48.35\% with masking.
With the 1,600-step checkpoint, direct distillation performs better (54.08\% vs. 52.55\%).

\begin{table}[!htb]
\centering
\caption{OPD with masking outperforms GRPO at similar GPU cost or with the same rollout count.}
\label{tab:early-rl-budget}
\small
\setlength{\tabcolsep}{3pt}
\renewcommand{\arraystretch}{1.12}
\begin{tabular*}{\linewidth}{@{\extracolsep{\fill}}lrrrrrr@{}}
\toprule
\textbf{Method} & \textbf{Steps} & \textbf{GPU-hours} & \textbf{AIME24} & \textbf{AIME25} & \textbf{AMC23} & \textbf{Macro Avg@16 (\%)} \\
\midrule
JustRL-1.5B at step 400 & 0 & 0 & 35.83 & 25.83 & 78.75 & 46.81 \\
\midrule
Continued GRPO & 25 & 45.43 & 38.54 & 26.46 & 78.28 & 47.76 \\
Continued GRPO & 26 & 47.25 & 38.54 & 26.67 & 78.75 & 47.99 \\
\midrule
Standard OPD & 200 & 50.39 & 29.17 & 22.29 & 70.00 & 40.49 \\
OPD with masking & 200 & 46.66 & 38.96 & 28.75 & 83.44 & \textbf{50.38} \\
\bottomrule
\end{tabular*}
\end{table}

\paragraph{Masked OPD vs. continued RL at comparable budgets}
\label{mask_vs_rl}
Once we have the 400-step JustRL-1.5B checkpoint, should we continue GRPO~\citep{shao2024deepseekmath} or switch to OPD with masking?
\tabref{tab:early-rl-budget} shows that OPD with masking yields higher Macro Avg@16 under different budget comparisons.
Starting from the same 400-step JustRL-1.5B checkpoint, OPD with masking scores 50.38\%.
GRPO scores 47.99\% at similar GPU cost and 47.76\% with the same number of rollouts (51,200).

\paragraph{Effect of train--test overlap on the comparison}
At similar GPU cost (\tabref{tab:early-rl-budget}), OPD with masking outperforms continued GRPO after we exclude overlapping problems from the evaluation.
Removing the five AMC23 problems that also appear in DAPO-Math-17K reduces the gap in Macro Avg@16 from 2.40 to 2.26 pp. 
Excluding five additional potential matches narrows the gap to 1.60 pp.

{\setlength{\columnsep}{12pt}\setlength{\intextsep}{0pt}\begin{wrapfigure}[14]{r}{0.54\linewidth}
    \centering
    \includegraphics[width=\linewidth]{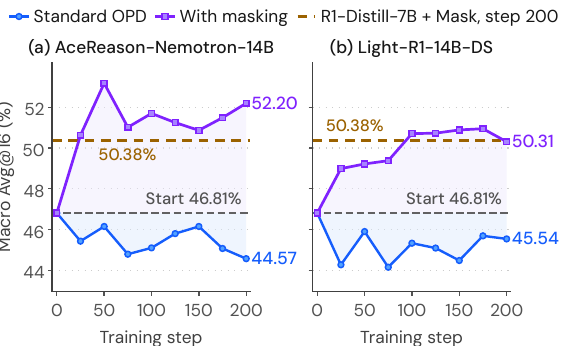}
    \captionsetup{skip=5pt}
    \caption{OPD with and without masking for two 14B teachers.}
    \label{fig:rl-14b}
\end{wrapfigure}
\paragraph{Generalization across teachers}
\label{app:rl-14b}
We repeat the experiment in \figref[a]{fig:rl-shift-continued-opd} with two 14B teachers, starting from the same 400-step JustRL-1.5B checkpoint.
\figref{fig:rl-14b} shows the OPD training dynamics.
For both teachers, the student scores below its initial Macro Avg@16 of 46.81\% under standard OPD and above it with masking at all eight evaluations from step 25 to step 200.
At step~200, masking raises Macro Avg@16 from 44.57\% to 52.20\% with AceReason-Nemotron-14B~\citep{NEURIPS2025_9fc2aa7f} and from 45.54\% to 50.31\% with Light-R1-14B-DS~\citep{wen-etal-2025-light}.

\par}

\paragraph{Experimental details for \figref[b]{fig:rl-shift-continued-opd}}
\label{app:midpoint-updates}
Panels (a) and (b) use different runs for the first 50 steps of standard OPD, so their step-50 scores differ slightly (42.20\% vs. 42.43\%). 
At step 51 in panel (b), all three masks are applied to the same batch, and each drops 61,917 positive and 86,184 negative updates (8.9\% of valid tokens).

\subsection{Using Early RL Updates to Guide Further On-Policy Distillation}
\label{app:direct-rl-changes}

Can we use changes in token probabilities during early RL to further improve the student without an external teacher?
We find that following the direction of early RL changes alone leads to training collapse.
However, the student can improve when we also use their magnitude to determine how far to move in that direction.
This suggests that a model’s past updates can themselves provide supervision for further learning.

{\setlength{\columnsep}{12pt}\setlength{\intextsep}{0pt}
\begin{wraptable}[12]{r}{0.47\linewidth}
\setlength{\tabcolsep}{3pt}
\captionsetup{skip=4pt}
\centering
\caption{Macro Avg@16 (\%) after 200 steps.
For a sampled token given its prefix, $\Delta_{\mathrm{RL}}$ and $\Delta_\theta$ are the changes in log probability during early RL and since the checkpoint, respectively.
Top~20\% selects positions with the largest $|\Delta_{\mathrm{RL}}|$.}
\label{tab:teacher-free-signs}
\small
\begin{tabular*}{\linewidth}{@{\extracolsep{\fill}}lllr@{}}
\toprule
\textbf{Rule} & \textbf{Update sign} & \textbf{Positions} & \textbf{Score} \\
\midrule
\multicolumn{3}{@{}l}{Base checkpoint} & 46.81 \\
\multicolumn{3}{@{}l}{w/ masking} & 50.38 \\
\midrule
Fixed & $\operatorname{sign}(\Delta_{\mathrm{RL}})$ & Top 20\% & 0.47 \\
Fixed & $\operatorname{sign}(\Delta_{\mathrm{RL}})$ & All & 0.42 \\
Adaptive & $\operatorname{sign}(\Delta_{\mathrm{RL}}-\Delta_\theta)$ & All & \textbf{49.67} \\
\bottomrule
\end{tabular*}
\end{wraptable}
We start from the 400-step JustRL checkpoint.
With fixed signs, we keep pushing each sampled token's probability in the same direction as during early RL.
\tabref{tab:teacher-free-signs} shows that after OPD, Macro Avg@16 falls to 0.47\% with updates at the top 20\% of positions and to 0.42\% with updates at all positions.

Instead, with adaptive signs, we use the change in log probability during early RL as the target for the change since the checkpoint.
If early RL doubled a token's probability from $0.1$ to $0.2$, the target is another doubling to $0.4$.
The update sign is positive below $0.4$, zero at $0.4$, and negative above it.
Applying this rule at all positions raises Macro Avg@16 from 46.81\% to 49.67\% in 200 steps without an external teacher, close to the 50.38\% achieved by OPD with masking (\tabref{tab:early-rl-budget}).\par}

%% file: sections/appendix/E_extended_related_work.tex
\section{Extended Related Work}
\label{app:extended-related-work}

\paragraph{Teacher quality in on-policy distillation}
Sequence-level distillation trains students on teacher-generated responses~\citep{Kim2016SeqKD}, which can lead to exposure bias when students generate their own prefixes at test time~\citep{bengio2015scheduled}.
OPD~\citep{lin2020autoregressive,Gu2024MiniLLM,Agarwal2024GKD} addresses this mismatch by using the teacher's next-token predictions~\citep{hinton2015distilling} on student prefixes.
Student rollouts can be reused across steps~\citep{ko2024distillm} or contrasted with teacher rollouts~\citep{ko2025distillm2}.
OPD can further combine capabilities across training stages~\citep{glm5team2026glm5,yang2026nemotroncascade2}, domains~\citep{xiaomi2026mimov26,nvidia2026nemotron35}, and reasoning budgets~\citep{deepseek2026v4,kimiteam2026k3,mistralai2026large4}.
Despite these successes, a stronger OPD teacher can yield a worse student~\citep{cho2019efficacy,busbridge2025distillation,li2026rethinking,Demystifying_On_Wang_2026}.
Recent work evaluates teachers on student prefixes~\citep{On_the_Off_Poli_Huang_2026,yang2026distilling,zhu2026manyfaces,fu2026revisiting}.
We ask whether mismatches in advantage signs between stronger and weaker teachers on the same sampled tokens explain this gap.

\paragraph{Advantage signs and token updates}
OPD methods vary the distillation loss~\citep{jin2026entropyaware,jang2026stable}, adjust token rewards~\citep{yang2026learning,zhao2026poweropd}, or select positions using teacher--student KL divergence~\citep{xu2026tip,wang2026teachability}.
Studies of update direction examine when negative updates degrade OPD performance~\citep{jia2026asymmetric,ko2026relaxed,ding2026does} and whether students can learn from advantage signs alone~\citep{xiao2026tvregulated,lin2026klfree}.
Prior work also compares the logit gradients of OPD and the student's success probability~\citep{armandpour2026unmasking}.
To isolate the role of signs, we swap them between teachers while keeping each teacher's advantage magnitudes fixed.
We then identify where sign mismatches matter most and test whether parameter gradients at these positions align with the RL update.

\paragraph{Choosing which updates to mask}
In multi-teacher OPD~\citep{Ma2026MOPD,coreteam2026mimov2flashtechnicalreport,nvidia2026nemotron3ultra}, C-MOPD~\citep{lin2026klfree} sets the reward to zero when another teacher opposes the domain teacher's sign with an advantage magnitude at or above a threshold.
At critical positions, we compare masking matched signs with masking mismatched signs, holding the counts of masked positive and negative updates fixed. In self-distillation, the student uses its own predictions conditioned on privileged information as training targets~\citep{zhao2026selfdistilledreasoneronpolicyselfdistillation,shenfeld2026selfdistillation,hubotter2026reinforcement,kim2026why}. In contrast, we use predictions from the student's early RL checkpoint as a reference to identify which updates from another teacher to mask.